\pdfoutput=1
\documentclass[conference]{IEEEtran}
\IEEEoverridecommandlockouts %

\usepackage[T1]{fontenc}
\usepackage{amsmath,amssymb}
\usepackage{graphicx}
\usepackage{booktabs}
\usepackage{array}
\usepackage{xcolor}
\usepackage{cite}
\usepackage{url}
\usepackage[hidelinks]{hyperref}
\hypersetup{pdftitle={Estimation of Dense Pinna Landmarks from 3D Head Meshes},
  pdfauthor={Zhenxian Li, Yi Zhu, Yuanyuan Bao},
  pdfkeywords={pinna landmarks, head-related transfer function, 3D head scans, DiffusionNet, heatmap
  regression, boundary element method}}
\usepackage[protrusion=true,expansion=true]{microtype}

\newcommand{\NMeshes}{58} %
\newcommand{\NSubjects}{55} %
\newcommand{\NEars}{110} %
\newcommand{\NLandmarks}{205} %
\newcommand{\NOuterHelix}{49} %
\newcommand{\NConcha}{68} %
\newcommand{\NFossa}{18} %
\newcommand{\NInnerHelix}{70} %
\newcommand{\NFolds}{5} %
\newcommand{\NSubjPerFold}{11} %
\newcommand{\NTrainEars}{88} %
\newcommand{\NTrainSubjects}{44} %
\newcommand{\NSeeds}{3} %
\newcommand{\NMembers}{18} %
\newcommand{\NGroups}{10} %
\newcommand{\NBoot}{10\,000} %
\newcommand{\NRepeatEars}{3} %
\newcommand{\NStudyEars}{10} %
\newcommand{\NPerturbEars}{3} %
\newcommand{\NControlMembers}{6} %
\newcommand{\NEnsOrders}{20} %
\newcommand{\PosthocGainMM}{0.005} %
\newcommand{\LiftResidMedianMM}{0.14} %
\newcommand{\LiftResidPNinetyFiveMM}{0.30} %
\newcommand{\LiftResidAboveOnePct}{0.34} %
\newcommand{\EdgeLenMinMM}{0.50} %
\newcommand{\EdgeLenMaxMM}{0.70} %
\newcommand{\SpacingCVMin}{0.16} %
\newcommand{\SpacingCVMax}{0.23} %
\newcommand{\SpacingSplitRLo}{0.80} %
\newcommand{\SpacingSplitRHi}{0.95} %
\newcommand{\SpacingSplitRFossa}{0.10} %
\newcommand{\MainErrMM}{1.65} %
\newcommand{\MainCILo}{1.53} %
\newcommand{\MainCIHi}{1.77}
\newcommand{\MainMedianSubjMM}{1.53} %
\newcommand{\MainPNinetySubjMM}{2.23} %
\newcommand{\MainWorstSubjMM}{3.62} %
\newcommand{\MainFoldLo}{1.47} %
\newcommand{\MainFoldHi}{1.75}
\newcommand{\MainAlongMM}{1.39} %
\newcommand{\MainAcrossMM}{0.62} %
\newcommand{\ResidAcrossMM}{0.62} %
\newcommand{\MainAlongSqPct}{83} %
\newcommand{\SurfErrMM}{1.71} %
\newcommand{\ImageErrMM}{1.71} %
\newcommand{\ImageFirstStageErrMM}{1.76} %
\newcommand{\StageAErrMM}{2.07} %
\newcommand{\StageACILo}{1.93} %
\newcommand{\StageACIHi}{2.23}
\newcommand{\RigidErrMM}{3.16} %
\newcommand{\ASMErrMM}{3.12} %
\newcommand{\PointNetErrMM}{3.15} %
\newcommand{\SingleViewErrMM}{1.88} %
\newcommand{\BestSingleMember}{hm, seed 1} %
\newcommand{\FamScratchMean}{1.88} %
\newcommand{\FamScratchLo}{1.87} %
\newcommand{\FamScratchHi}{1.89} %
\newcommand{\FamScratchSnapGain}{\ensuremath{-0.05}} %
\newcommand{\FamHmMean}{1.88} %
\newcommand{\FamHmLo}{1.86} %
\newcommand{\FamHmHi}{1.89} %
\newcommand{\FamHmSnapGain}{\ensuremath{-0.05}} %
\newcommand{\FamPreMean}{1.93} %
\newcommand{\FamPreLo}{1.93} %
\newcommand{\FamPreHi}{1.94} %
\newcommand{\FamPreSnapGain}{\ensuremath{0.00}} %
\newcommand{\FamCanonMean}{2.06} %
\newcommand{\FamCanonLo}{2.05} %
\newcommand{\FamCanonHi}{2.08} %
\newcommand{\FamCanonSnapGain}{\ensuremath{-0.05}} %
\newcommand{\FamCanhmMean}{2.05} %
\newcommand{\FamCanhmLo}{2.04} %
\newcommand{\FamCanhmHi}{2.07} %
\newcommand{\FamCanhmSnapGain}{\ensuremath{-0.06}} %
\newcommand{\FamCanpreMean}{2.03} %
\newcommand{\FamCanpreLo}{2.01} %
\newcommand{\FamCanpreHi}{2.04} %
\newcommand{\FamCanpreSnapGain}{\ensuremath{-0.01}} %
\newcommand{\EnsembleSizeSurf}{18} %
\newcommand{\EnsembleSizeImage}{10} %
\newcommand{\RepairedEars}{2} %
\newcommand{\RepairTauLo}{2.50} %
\newcommand{\RepairTauHi}{2.78} %
\newcommand{\PriorErrMM}{2.07} %
\newcommand{\PriorRepairedErrMM}{2.04} %
\newcommand{\MinDetectableDiffMM}{0.18} %
\newcommand{\MinDetectableFusedSurfMM}{0.02} %
\newcommand{\CorrImageSurfSubj}{0.94} %
\newcommand{\CorrFusedStageASubj}{0.82} %
\newcommand{\CorrImageSurfEar}{0.92} %
\newcommand{\PointNetTrainLossLo}{1.34} %
\newcommand{\PointNetTrainLossHi}{1.60}
\newcommand{\ASMEdgeSearchFolds}{3} %
\newcommand{\ASMEdgeVarLoFolds}{3} %
\newcommand{\ASMEdgeIterLoFolds}{3} %
\newcommand{\TOneMeanShapeMean}{5.38} %
\newcommand{\TOneMeanShapeCI}{4.94--5.85} %
\newcommand{\TOneMeanShapeMedian}{5.28} %
\newcommand{\TOneMeanShapePNinety}{8.13} %
\newcommand{\TOneMeanShapeOuterHelix}{5.47} %
\newcommand{\TOneMeanShapeConcha}{4.77} %
\newcommand{\TOneMeanShapeFossa}{5.95} %
\newcommand{\TOneMeanShapeInnerHelix}{5.78} %
\newcommand{\TOneMeanShapeAlong}{2.95} %
\newcommand{\TOneMeanShapeAcross}{3.93} %
\newcommand{\TOneMeanShapeDeltaA}{\ensuremath{+3.31}} %
\newcommand{\TOneMeanShapeDeltaACI}{\ensuremath{[+2.89,\,+3.76]}} %
\newcommand{\TOneMeanShapeDeltaASubj}{0} %
\newcommand{\TOneRigidTemplateMean}{3.54} %
\newcommand{\TOneRigidTemplateCI}{3.26--3.85} %
\newcommand{\TOneRigidTemplateMedian}{3.38} %
\newcommand{\TOneRigidTemplatePNinety}{4.64} %
\newcommand{\TOneRigidTemplateOuterHelix}{3.60} %
\newcommand{\TOneRigidTemplateConcha}{3.11} %
\newcommand{\TOneRigidTemplateFossa}{3.75} %
\newcommand{\TOneRigidTemplateInnerHelix}{3.85} %
\newcommand{\TOneRigidTemplateAlong}{2.34} %
\newcommand{\TOneRigidTemplateAcross}{2.19} %
\newcommand{\TOneRigidTemplateDeltaA}{\ensuremath{+1.46}} %
\newcommand{\TOneRigidTemplateDeltaACI}{\ensuremath{[+1.22,\,+1.76]}} %
\newcommand{\TOneRigidTemplateDeltaASubj}{0} %
\newcommand{\TOneRigidMeanMean}{3.16} %
\newcommand{\TOneRigidMeanCI}{2.93--3.39} %
\newcommand{\TOneRigidMeanMedian}{3.11} %
\newcommand{\TOneRigidMeanPNinety}{4.22} %
\newcommand{\TOneRigidMeanOuterHelix}{3.42} %
\newcommand{\TOneRigidMeanConcha}{2.37} %
\newcommand{\TOneRigidMeanFossa}{3.10} %
\newcommand{\TOneRigidMeanInnerHelix}{3.74} %
\newcommand{\TOneRigidMeanAlong}{2.02} %
\newcommand{\TOneRigidMeanAcross}{2.01} %
\newcommand{\TOneRigidMeanDeltaA}{\ensuremath{+1.08}} %
\newcommand{\TOneRigidMeanDeltaACI}{\ensuremath{[+0.90,\,+1.27]}} %
\newcommand{\TOneRigidMeanDeltaASubj}{2} %
\newcommand{\TOneASMMean}{3.12} %
\newcommand{\TOneASMCI}{2.89--3.35} %
\newcommand{\TOneASMMedian}{2.83} %
\newcommand{\TOneASMPNinety}{4.43} %
\newcommand{\TOneASMOuterHelix}{4.36} %
\newcommand{\TOneASMConcha}{2.77} %
\newcommand{\TOneASMFossa}{2.24} %
\newcommand{\TOneASMInnerHelix}{2.80} %
\newcommand{\TOneASMAlong}{2.06} %
\newcommand{\TOneASMAcross}{1.82} %
\newcommand{\TOneASMDeltaA}{\ensuremath{+1.04}} %
\newcommand{\TOneASMDeltaACI}{\ensuremath{[+0.81,\,+1.28]}} %
\newcommand{\TOneASMDeltaASubj}{5} %
\newcommand{\TOnePointNetMean}{3.15} %
\newcommand{\TOnePointNetCI}{2.90--3.43} %
\newcommand{\TOnePointNetMedian}{2.86} %
\newcommand{\TOnePointNetPNinety}{4.08} %
\newcommand{\TOnePointNetOuterHelix}{3.47} %
\newcommand{\TOnePointNetConcha}{2.74} %
\newcommand{\TOnePointNetFossa}{3.18} %
\newcommand{\TOnePointNetInnerHelix}{3.32} %
\newcommand{\TOnePointNetAlong}{2.12} %
\newcommand{\TOnePointNetAcross}{1.92} %
\newcommand{\TOnePointNetDeltaA}{\ensuremath{+1.08}} %
\newcommand{\TOnePointNetDeltaACI}{\ensuremath{[+0.85,\,+1.32]}} %
\newcommand{\TOnePointNetDeltaASubj}{1} %
\newcommand{\TOneSingleViewMean}{1.88} %
\newcommand{\TOneSingleViewCI}{1.76--2.02} %
\newcommand{\TOneSingleViewMedian}{1.74} %
\newcommand{\TOneSingleViewPNinety}{2.53} %
\newcommand{\TOneSingleViewOuterHelix}{2.38} %
\newcommand{\TOneSingleViewConcha}{1.48} %
\newcommand{\TOneSingleViewFossa}{1.70} %
\newcommand{\TOneSingleViewInnerHelix}{1.98} %
\newcommand{\TOneSingleViewAlong}{1.52} %
\newcommand{\TOneSingleViewAcross}{0.78} %
\newcommand{\TOneSingleViewDeltaA}{\ensuremath{-0.19}} %
\newcommand{\TOneSingleViewDeltaACI}{\ensuremath{[-0.29,\,-0.09]}} %
\newcommand{\TOneSingleViewDeltaASubj}{35} %
\newcommand{\TOneStageAMean}{2.07} %
\newcommand{\TOneStageACI}{1.93--2.23} %
\newcommand{\TOneStageAMedian}{1.93} %
\newcommand{\TOneStageAPNinety}{2.72} %
\newcommand{\TOneStageAOuterHelix}{2.44} %
\newcommand{\TOneStageAConcha}{1.61} %
\newcommand{\TOneStageAFossa}{1.84} %
\newcommand{\TOneStageAInnerHelix}{2.32} %
\newcommand{\TOneStageAAlong}{1.66} %
\newcommand{\TOneStageAAcross}{0.92} %
\newcommand{\TOneBestMemberMean}{1.86} %
\newcommand{\TOneBestMemberCI}{1.76--1.98} %
\newcommand{\TOneBestMemberMedian}{1.77} %
\newcommand{\TOneBestMemberPNinety}{2.27} %
\newcommand{\TOneBestMemberOuterHelix}{2.19} %
\newcommand{\TOneBestMemberConcha}{1.45} %
\newcommand{\TOneBestMemberFossa}{1.86} %
\newcommand{\TOneBestMemberInnerHelix}{2.04} %
\newcommand{\TOneBestMemberAlong}{1.55} %
\newcommand{\TOneBestMemberAcross}{0.73} %
\newcommand{\TOneBestMemberDeltaA}{\ensuremath{-0.21}} %
\newcommand{\TOneBestMemberDeltaACI}{\ensuremath{[-0.31,\,-0.12]}} %
\newcommand{\TOneBestMemberDeltaASubj}{37} %
\newcommand{\TOneSurfaceMean}{1.71} %
\newcommand{\TOneSurfaceCI}{1.60--1.84} %
\newcommand{\TOneSurfaceMedian}{1.56} %
\newcommand{\TOneSurfacePNinety}{2.17} %
\newcommand{\TOneSurfaceOuterHelix}{2.03} %
\newcommand{\TOneSurfaceConcha}{1.30} %
\newcommand{\TOneSurfaceFossa}{1.65} %
\newcommand{\TOneSurfaceInnerHelix}{1.91} %
\newcommand{\TOneSurfaceAlong}{1.44} %
\newcommand{\TOneSurfaceAcross}{0.66} %
\newcommand{\TOneSurfaceDeltaA}{\ensuremath{-0.36}} %
\newcommand{\TOneSurfaceDeltaACI}{\ensuremath{[-0.44,\,-0.28]}} %
\newcommand{\TOneSurfaceDeltaASubj}{52} %
\newcommand{\TOneImageMean}{1.71} %
\newcommand{\TOneImageCI}{1.60--1.84} %
\newcommand{\TOneImageMedian}{1.59} %
\newcommand{\TOneImagePNinety}{2.34} %
\newcommand{\TOneImageOuterHelix}{2.13} %
\newcommand{\TOneImageConcha}{1.26} %
\newcommand{\TOneImageFossa}{1.60} %
\newcommand{\TOneImageInnerHelix}{1.89} %
\newcommand{\TOneImageAlong}{1.44} %
\newcommand{\TOneImageAcross}{0.65} %
\newcommand{\TOneImageDeltaA}{\ensuremath{-0.36}} %
\newcommand{\TOneImageDeltaACI}{\ensuremath{[-0.46,\,-0.27]}} %
\newcommand{\TOneImageDeltaASubj}{44} %
\newcommand{\TOneFusedMean}{1.65} %
\newcommand{\TOneFusedCI}{1.53--1.77} %
\newcommand{\TOneFusedMedian}{1.53} %
\newcommand{\TOneFusedPNinety}{2.23} %
\newcommand{\TOneFusedOuterHelix}{1.99} %
\newcommand{\TOneFusedConcha}{1.22} %
\newcommand{\TOneFusedFossa}{1.57} %
\newcommand{\TOneFusedInnerHelix}{1.84} %
\newcommand{\TOneFusedAlong}{1.39} %
\newcommand{\TOneFusedAcross}{0.62} %
\newcommand{\TOneFusedDeltaA}{\ensuremath{-0.43}} %
\newcommand{\TOneFusedDeltaACI}{\ensuremath{[-0.51,\,-0.34]}} %
\newcommand{\TOneFusedDeltaASubj}{54} %
\newcommand{\PFusedSurfDiff}{\ensuremath{-0.07}} %
\newcommand{\PFusedSurfCI}{\ensuremath{[-0.09,\,-0.05]}} %
\newcommand{\PFusedSurfSubj}{43} %
\newcommand{\PFusedImageDiff}{\ensuremath{-0.07}} %
\newcommand{\PFusedImageCI}{\ensuremath{[-0.09,\,-0.04]}} %
\newcommand{\PFusedImageSubj}{40} %
\newcommand{\PCorrectorDiff}{\ensuremath{-0.07}} %
\newcommand{\PCorrectorCI}{\ensuremath{[-0.11,\,-0.03]}} %
\newcommand{\PImageSingleDiff}{\ensuremath{-0.17}} %
\newcommand{\PImageSingleCI}{\ensuremath{[-0.21,\,-0.13]}} %
\newcommand{\PImageSingleSubj}{49} %
\newcommand{\PSurfBestDiff}{\ensuremath{-0.15}} %
\newcommand{\PSurfBestCI}{\ensuremath{[-0.19,\,-0.11]}} %
\newcommand{\PSurfBestSubj}{49} %
\newcommand{\PASMPointNetDiff}{\ensuremath{-0.03}} %
\newcommand{\PASMPointNetCI}{\ensuremath{[-0.33,\,+0.25]}} %
\newcommand{\TTwoCanonNew}{1.82} %
\newcommand{\TTwoCanonDiffThree}{\ensuremath{+0.121}} %
\newcommand{\TTwoCanonCIThree}{\ensuremath{[+0.077,\,+0.169]}} %
\newcommand{\TTwoCanonSubj}{13} %
\newcommand{\TTwoCanonFolds}{0} %
\newcommand{\TTwoCanonNoPriorDiffThree}{\ensuremath{+0.153}} %
\newcommand{\TTwoCanonNoPriorCIThree}{\ensuremath{[+0.101,\,+0.211]}} %
\newcommand{\TTwoAllVsCropNew}{1.71} %
\newcommand{\TTwoAllVsCropDiffThree}{\ensuremath{+0.015}} %
\newcommand{\TTwoAllVsCropCIThree}{\ensuremath{[+0.004,\,+0.027]}} %
\newcommand{\TTwoAllVsCropSubj}{22} %
\newcommand{\TTwoAllVsCropFolds}{0} %
\newcommand{\TTwoPoolNew}{1.71} %
\newcommand{\TTwoPoolDiffThree}{\ensuremath{-0.007}} %
\newcommand{\TTwoPoolCIThree}{\ensuremath{[-0.011,\,-0.003]}} %
\newcommand{\TTwoPoolSubj}{37} %
\newcommand{\TTwoPoolFolds}{5} %
\newcommand{\TTwoDirectionalNew}{1.65} %
\newcommand{\TTwoDirectionalDiffThree}{\ensuremath{0.000}} %
\newcommand{\TTwoDirectionalCIThree}{\ensuremath{[-0.002,\,+0.002]}} %
\newcommand{\TTwoDirectionalSubj}{26} %
\newcommand{\TTwoDirectionalFolds}{3} %
\newcommand{\TTwoHalfDirNew}{1.65} %
\newcommand{\TTwoHalfDirDiffThree}{\ensuremath{-0.001}} %
\newcommand{\TTwoHalfDirCIThree}{\ensuremath{[-0.008,\,+0.006]}} %
\newcommand{\TTwoHalfDirSubj}{31} %
\newcommand{\TTwoHalfDirFolds}{2} %
\newcommand{\TTwoFusedSurfNew}{1.65} %
\newcommand{\TTwoFusedSurfDiffThree}{\ensuremath{-0.067}} %
\newcommand{\TTwoFusedSurfCIThree}{\ensuremath{[-0.087,\,-0.047]}} %
\newcommand{\TTwoFusedSurfSubj}{43} %
\newcommand{\TTwoFusedSurfFolds}{5} %
\newcommand{\TTwoFusedImageNew}{1.65} %
\newcommand{\TTwoFusedImageDiffThree}{\ensuremath{-0.067}} %
\newcommand{\TTwoFusedImageCIThree}{\ensuremath{[-0.091,\,-0.043]}} %
\newcommand{\TTwoFusedImageSubj}{40} %
\newcommand{\TTwoFusedImageFolds}{5} %
\newcommand{\TTwoPretrainNew}{1.71} %
\newcommand{\TTwoPretrainDiffThree}{\ensuremath{-0.006}} %
\newcommand{\TTwoPretrainCIThree}{\ensuremath{[-0.015,\,+0.003]}} %
\newcommand{\TTwoPretrainSubj}{29} %
\newcommand{\TTwoPretrainFolds}{4} %
\newcommand{\TTwoCutoutNew}{1.71} %
\newcommand{\TTwoCutoutDiffThree}{\ensuremath{-0.004}} %
\newcommand{\TTwoCutoutCIThree}{\ensuremath{[-0.019,\,+0.009]}} %
\newcommand{\TTwoCutoutSubj}{29} %
\newcommand{\TTwoCutoutFolds}{3} %
\newcommand{\TTwoPretrainPreADiffThree}{\ensuremath{-0.026}} %
\newcommand{\TTwoPretrainPreBDiffThree}{\ensuremath{-0.043}} %
\newcommand{\TTwoPretrainCanpreADiffThree}{\ensuremath{+0.046}} %
\newcommand{\TTwoPretrainCanpreBDiffThree}{\ensuremath{-0.006}} %
\newcommand{\AblCutoutDecision}{not adopted} %
\newcommand{\CropNineErrMM}{1.70} %
\newcommand{\FusionInSampleErrMM}{1.63} %
\newcommand{\FusionMeanWAlongLo}{0.53} %
\newcommand{\FusionMeanWAlongHi}{0.58}
\newcommand{\FusionMeanWAcrossLo}{0.49} %
\newcommand{\FusionMeanWAcrossHi}{0.52}
\newcommand{\AblPoolGainAbsMM}{0.007} %
\newcommand{\AblPoolGainRelPct}{0.4} %
\newcommand{\ErrFusedAnchorsMM}{2.10} %
\newcommand{\ErrFusedInteriorMM}{1.63} %
\newcommand{\ErrFusedWorstLandmark}{205} %
\newcommand{\ErrFusedWorstLandmarkMM}{3.45} %
\newcommand{\ErrFusedBestEarMM}{0.85} %
\newcommand{\ErrFusedWorstEarMM}{4.00} %
\newcommand{\ErrFusedOuterHelixAlongSqPct}{88} %
\newcommand{\ErrFusedFossaAlong}{0.82} %
\newcommand{\ErrFusedFossaAcross}{1.19} %
\newcommand{\ErrFusedFossaAlongSqPct}{38} %
\newcommand{\ErrFusedInnerHelixAlongSqPct}{93} %
\newcommand{\ErrStageAAlongSqPct}{78} %
\newcommand{\ErrSurfaceAlongSqPct}{83} %
\newcommand{\ErrImageAlongSqPct}{83} %
\newcommand{\ErrASMAlongSqPct}{43} %
\newcommand{\ErrPointNetAlongSqPct}{55} %
\newcommand{\LCStageAAtQuarter}{2.38} %
\newcommand{\LCStageAAtFull}{2.07} %
\newcommand{\LCStageALastStep}{\ensuremath{-0.02}} %
\newcommand{\LCStageALastStepCI}{\ensuremath{[-0.08,\,+0.04]}} %
\newcommand{\LCSurfaceAtQuarter}{2.33} %
\newcommand{\LCSurfaceAtFull}{1.88} %
\newcommand{\LCSurfaceInvA}{1.77} %
\newcommand{\LCSurfaceInvACI}{1.67--1.88} %
\newcommand{\LCSurfaceLastStep}{\ensuremath{-0.09}} %
\newcommand{\LCSurfaceLastStepCI}{\ensuremath{[-0.12,\,-0.06]}} %
\newcommand{\LCImageAtQuarter}{2.21} %
\newcommand{\LCImageAtFull}{1.88} %
\newcommand{\LCImageInvA}{1.78} %
\newcommand{\LCImageInvACI}{1.66--1.91} %
\newcommand{\LCImageLastStep}{\ensuremath{-0.05}} %
\newcommand{\LCImageLastStepCI}{\ensuremath{[-0.08,\,-0.02]}} %
\newcommand{\LCFusedAtQuarter}{2.01} %
\newcommand{\LCFusedAtFull}{1.71} %
\newcommand{\LCFusedInvA}{1.63} %
\newcommand{\LCFusedInvACI}{1.52--1.75} %
\newcommand{\LCFusedLastStep}{\ensuremath{-0.05}} %
\newcommand{\LCFusedLastStepCI}{\ensuremath{[-0.07,\,-0.03]}} %
\newcommand{\EnsSurfRoundsKnee}{1} %
\newcommand{\EnsSurfRoundsPosthocKnee}{6} %
\newcommand{\EnsSurfRoundsOne}{1.86} %
\newcommand{\EnsSurfRoundsFull}{1.71} %
\newcommand{\EnsSurfRoundsHalfOne}{0.13} %
\newcommand{\EnsSurfRoundsHalfFull}{0.12} %
\newcommand{\EnsSurfRoundsGainOneTwoAbs}{0.036} %
\newcommand{\EnsSurfRoundsPosthocToFull}{0.027} %
\newcommand{\EnsSurfRoundsMaxGain}{0.043} %
\newcommand{\EnsSurfBlocksGainOneTwoAbs}{0.008} %
\newcommand{\EnsSurfBlocksMaxGain}{0.056} %
\newcommand{\EnsImageKnee}{1} %
\newcommand{\EnsImagePosthocKnee}{9} %
\newcommand{\EnsImageOne}{1.99} %
\newcommand{\EnsImageFull}{1.71} %
\newcommand{\EnsImagePosthocToFull}{0.005} %
\newcommand{\ImageChosenK}{0} %
\newcommand{\ImageChosenQ}{4, 8} %
\newcommand{\ImageFirstKSixtyFolds}{3} %
\newcommand{\ImageFirstKZeroFolds}{2} %
\newcommand{\RepAMean}{1.46} %
\newcommand{\RepAAlong}{1.09} %
\newcommand{\RepAAcross}{0.74} %
\newcommand{\RepAPx}{2.3} %
\newcommand{\RepBMean}{1.01} %
\newcommand{\RepBAlong}{0.78} %
\newcommand{\RepBAcross}{0.49} %
\newcommand{\RepBPx}{1.5} %
\newcommand{\RepCMean}{1.14} %
\newcommand{\RepCAlong}{0.93} %
\newcommand{\RepCAcross}{0.48} %
\newcommand{\RepCPx}{1.8} %
\newcommand{\RepeatMeanMM}{1.20} %
\newcommand{\RepeatAlongMM}{0.94} %
\newcommand{\RepeatAcrossMM}{0.57} %
\newcommand{\RepeatMinMM}{1.01} %
\newcommand{\RepeatMaxMM}{1.46} %
\newcommand{\EstAMean}{1.42} %
\newcommand{\EstAAlong}{0.98} %
\newcommand{\EstAAcross}{0.81} %
\newcommand{\EstBMean}{1.15} %
\newcommand{\EstBAlong}{0.92} %
\newcommand{\EstBAcross}{0.51} %
\newcommand{\EstCMean}{1.77} %
\newcommand{\EstCAlong}{1.47} %
\newcommand{\EstCAcross}{0.72} %
\newcommand{\EstOnRepeatMM}{1.45} %
\newcommand{\EstOnRepeatAlongMM}{1.13} %
\newcommand{\EstOnRepeatAcrossMM}{0.68} %
\newcommand{\ScaleOpsMaxRelDiff}{\ensuremath{1.4\times 10^{-4}}} %
\newcommand{\ScaleOpsDiffusionRelDiff}{\ensuremath{1.7\times 10^{-6}}} %
\newcommand{\ScaleOpsEars}{2} %
\newcommand{\ScaleOpsKEig}{128} %
\newcommand{\ScaleCurvMaxAbs}{4.0} %
\newcommand{\ScaleCurvPNinetyNine}{0.08} %
\newcommand{\ScaleCurvShareAboveTenthPct}{0.8} %
\newcommand{\ScaleCurvShareClippedPct}{0.7} %
\newcommand{\BEMFreqLoKHz}{3} %
\newcommand{\BEMFreqHiKHz}{15} %
\newcommand{\BEMFreqStepHz}{250} %
\newcommand{\BEMDirections}{325} %
\newcommand{\BEMDirMeasured}{72} %
\newcommand{\BEMDirSimulated}{255} %
\newcommand{\BEMDirMedianPlane}{31} %
\newcommand{\BEMSectorAz}{30} %
\newcommand{\BEMSectorElLo}{-45} %
\newcommand{\BEMSectorElHi}{90} %
\newcommand{\BEMFineEdgeMM}{2} %
\newcommand{\BEMFineRadiusMM}{45} %
\newcommand{\BEMCoarseEdgeMM}{5} %
\newcommand{\NotchBandLoKHz}{4.5} %
\newcommand{\NotchBandHiKHz}{14} %
\newcommand{\NotchProminenceDB}{10} %
\newcommand{\WarpSigmaMM}{2.5} %
\newcommand{\WarpFadeLoMM}{4} %
\newcommand{\WarpFadeHiMM}{12} %
\newcommand{\PertCorrLengthMM}{5} %
\newcommand{\NPertRuns}{54} %
\newcommand{\RemeshEdgeScalePct}{5} %
\newcommand{\PertEarA}{pp61, left} %
\newcommand{\PertFloorADB}{0.27} %
\newcommand{\PertEarB}{pp49, left} %
\newcommand{\PertFloorBDB}{0.66} %
\newcommand{\PertEarC}{pp76, left} %
\newcommand{\PertFloorCDB}{1.53} %
\newcommand{\PertFloorLoDB}{0.27} %
\newcommand{\PertFloorHiDB}{1.53} %
\newcommand{\PertRatioHalfMed}{2.3} %
\newcommand{\PertAlongOneMedDB}{1.04} %
\newcommand{\PertAlongOneLoDB}{0.68} %
\newcommand{\PertAlongOneHiDB}{1.52} %
\newcommand{\PertAlongOneNOneMedPct}{0.7} %
\newcommand{\PertAcrossOneMedDB}{2.61} %
\newcommand{\PertAcrossOneLoDB}{1.71} %
\newcommand{\PertAcrossOneHiDB}{4.11} %
\newcommand{\PertAcrossOneNOneMedPct}{2.1} %
\newcommand{\PertRatioOneMed}{2.0} %
\newcommand{\PertAcrossTwoNOneHiPct}{31.5} %
\newcommand{\PertRatioTwoMed}{2.0} %
\newcommand{\PertRatioAllLo}{1.2} %
\newcommand{\PertRatioAllHi}{4.8} %
\newcommand{\AcrossAlongRatio}{2.0} %
\newcommand{\PertFidelityLo}{0.66} %
\newcommand{\PertFidelityHi}{0.87} %
\newcommand{\StudyEarAShort}{pp30 R} %
\newcommand{\StudyEarAErr}{1.05} %
\newcommand{\StudyEarBShort}{pp72 R} %
\newcommand{\StudyEarBErr}{1.20} %
\newcommand{\StudyEarCShort}{pp89 L} %
\newcommand{\StudyEarCErr}{1.30} %
\newcommand{\StudyEarDShort}{pp59 R} %
\newcommand{\StudyEarDErr}{1.41} %
\newcommand{\StudyEarEShort}{pp09 L} %
\newcommand{\StudyEarEErr}{1.54} %
\newcommand{\StudyEarF}{pp31, left} %
\newcommand{\StudyEarFShort}{pp31 L} %
\newcommand{\StudyEarFErr}{1.62} %
\newcommand{\StudyEarGShort}{pp71 L} %
\newcommand{\StudyEarGErr}{1.71} %
\newcommand{\StudyEarHShort}{pp12 L} %
\newcommand{\StudyEarHErr}{1.88} %
\newcommand{\StudyEarIShort}{pp20 L} %
\newcommand{\StudyEarIErr}{2.07} %
\newcommand{\StudyEarJShort}{pp46 L} %
\newcommand{\StudyEarJErr}{2.32} %
\newcommand{\StudyFidelityLo}{0.72} %
\newcommand{\StudyFidelityHi}{0.92} %
\newcommand{\StudyReplacementEars}{the left ears of pp09 and pp46} %
\newcommand{\StudyReplacedEars}{the left ears of pp44 and pp82} %
\newcommand{\StudyTopDecileTargetMM}{2.64} %
\newcommand{\StudyTopDecileCandidatesN}{6} %
\newcommand{\StudyEarAFull}{1.70} %
\newcommand{\StudyEarAAcrossDB}{1.00} %
\newcommand{\StudyEarAAlongDB}{1.18} %
\newcommand{\StudyEarANOne}{0.3} %
\newcommand{\StudyEarANOneDirs}{12} %
\newcommand{\StudyEarAFloor}{2.56} %
\newcommand{\StudyEarABetween}{5.71} %
\newcommand{\StudyEarBFull}{2.54} %
\newcommand{\StudyEarBAcrossDB}{2.38} %
\newcommand{\StudyEarBAlongDB}{1.23} %
\newcommand{\StudyEarBNOne}{0.9} %
\newcommand{\StudyEarBNOneDirs}{17} %
\newcommand{\StudyEarBFloor}{2.28} %
\newcommand{\StudyEarBBetween}{5.74} %
\newcommand{\StudyEarCFull}{3.82} %
\newcommand{\StudyEarCAcrossDB}{1.20} %
\newcommand{\StudyEarCAlongDB}{3.31} %
\newcommand{\StudyEarCNOne}{2.6} %
\newcommand{\StudyEarCNOneDirs}{26} %
\newcommand{\StudyEarCFloor}{2.58} %
\newcommand{\StudyEarCBetween}{6.74} %
\newcommand{\StudyEarDFull}{1.91} %
\newcommand{\StudyEarDAcrossDB}{1.40} %
\newcommand{\StudyEarDAlongDB}{1.16} %
\newcommand{\StudyEarDNOne}{1.5} %
\newcommand{\StudyEarDNOneDirs}{19} %
\newcommand{\StudyEarDFloor}{1.36} %
\newcommand{\StudyEarDBetween}{5.94} %
\newcommand{\StudyEarEFull}{1.76} %
\newcommand{\StudyEarEAcrossDB}{1.54} %
\newcommand{\StudyEarEAlongDB}{1.04} %
\newcommand{\StudyEarENOne}{21.4} %
\newcommand{\StudyEarENOneDirs}{12} %
\newcommand{\StudyEarEFloor}{1.65} %
\newcommand{\StudyEarEBetween}{5.31} %
\newcommand{\StudyEarFFull}{2.08} %
\newcommand{\StudyEarFAcrossDB}{1.35} %
\newcommand{\StudyEarFAlongDB}{2.03} %
\newcommand{\StudyEarFNOne}{2.7} %
\newcommand{\StudyEarFNOneDirs}{10} %
\newcommand{\StudyEarFFloor}{3.39} %
\newcommand{\StudyEarFBetween}{7.06} %
\newcommand{\StudyEarGFull}{1.51} %
\newcommand{\StudyEarGAcrossDB}{1.04} %
\newcommand{\StudyEarGAlongDB}{1.20} %
\newcommand{\StudyEarGNOne}{3.3} %
\newcommand{\StudyEarGNOneDirs}{12} %
\newcommand{\StudyEarGFloor}{1.18} %
\newcommand{\StudyEarGBetween}{5.39} %
\newcommand{\StudyEarHFull}{2.88} %
\newcommand{\StudyEarHAcrossDB}{0.85} %
\newcommand{\StudyEarHAlongDB}{2.44} %
\newcommand{\StudyEarHNOne}{3.5} %
\newcommand{\StudyEarHNOneDirs}{15} %
\newcommand{\StudyEarHFloor}{2.46} %
\newcommand{\StudyEarHBetween}{5.55} %
\newcommand{\StudyEarIFull}{1.56} %
\newcommand{\StudyEarIAcrossDB}{1.07} %
\newcommand{\StudyEarIAlongDB}{1.83} %
\newcommand{\StudyEarINOne}{1.7} %
\newcommand{\StudyEarINOneDirs}{16} %
\newcommand{\StudyEarIFloor}{2.69} %
\newcommand{\StudyEarIBetween}{5.10} %
\newcommand{\StudyEarJFull}{2.30} %
\newcommand{\StudyEarJAcrossDB}{1.48} %
\newcommand{\StudyEarJAlongDB}{2.17} %
\newcommand{\StudyEarJNOne}{2.5} %
\newcommand{\StudyEarJNOneDirs}{19} %
\newcommand{\StudyEarJFloor}{3.53} %
\newcommand{\StudyEarJBetween}{7.08} %
\newcommand{\StudyChangeFullMedDB}{1.99} %
\newcommand{\StudyChangeFullLoDB}{1.51} %
\newcommand{\StudyChangeFullHiDB}{3.82} %
\newcommand{\StudyChangeAcrossMedDB}{1.27} %
\newcommand{\StudyChangeAcrossLoDB}{0.85} %
\newcommand{\StudyChangeAcrossHiDB}{2.38} %
\newcommand{\StudyChangeAlongMedDB}{1.53} %
\newcommand{\StudyChangeAlongLoDB}{1.04} %
\newcommand{\StudyChangeAlongHiDB}{3.31} %
\newcommand{\StudyNOneFullMedPct}{2.6} %
\newcommand{\StudyNOneFullLoPct}{0.3} %
\newcommand{\StudyNOneFullHiPct}{21.4} %
\newcommand{\StudyRatioMed}{0.8} %
\newcommand{\StudyRatioLo}{0.3} %
\newcommand{\StudyRatioHi}{1.9} %
\newcommand{\StudyFloorMedDB}{2.51} %
\newcommand{\StudyFloorLoDB}{1.18} %
\newcommand{\StudyFloorHiDB}{3.53} %
\newcommand{\StudyMeasuredMedDB}{6.53} %
\newcommand{\StudyMeasuredLoDB}{4.96} %
\newcommand{\StudyMeasuredHiDB}{7.98} %
\newcommand{\StudyBetweenMedDB}{5.73} %
\newcommand{\RefBetweenSimMedDB}{5.98} %
\newcommand{\RefBetweenSimLoDB}{2.74} %
\newcommand{\RefBetweenSimHiDB}{10.69} %
\newcommand{\RefBetweenMeasMedDB}{6.59} %
\newcommand{\RefBetweenNOneMedPct}{17.0} %
\newcommand{\StudyNOneDirsLo}{10} %
\newcommand{\StudyNOneDirsHi}{26} %
\newcommand{\StudyAboveFloorN}{6} %
\newcommand{\StudyBelowFloorN}{4} %
\newcommand{\StudyAboveRemeshHiN}{9} %
\newcommand{\StudyBelowRemeshHiEars}{pp71, left} %
\newcommand{\StudyNOneOutlierEar}{pp09, left} %
\newcommand{\StudyNOneOutlierDirs}{12} %
\newcommand{\StudyNOneOutlierJumpN}{8} %
\newcommand{\StudyNOneOutlierJumpLoKHz}{7.5} %
\newcommand{\StudyNOneOutlierJumpHiKHz}{10.1} %
\newcommand{\StudyNOneOutlierAcrossPct}{19.0} %
\newcommand{\OwnBetweenLeftMedDB}{6.15} %
\newcommand{\OwnBetweenLeftNPairs}{325} %
\newcommand{\OwnBetweenRightMedDB}{5.77} %
\newcommand{\OwnBetweenRightNPairs}{276} %
\newcommand{\OwnBetweenAllNOneMedPct}{17.8} %
\newcommand{\NEarsAboveStudyMax}{8} %
\newcommand{\StudyMaxQuantile}{0.92} %
\newcommand{\StudyMaxEarErrMM}{2.32} %
\newcommand{\NEarsAboveStudyMaxUntried}{2} %
\newcommand{\StudyAlongAboveAcrossN}{7} %
\newcommand{\AllEarsMaxErrMM}{4.00} %
\newcommand{\TeaserHead}{pp19} %
\newcommand{\TeaserHeadSide}{left} %
\newcommand{\BenchSubject}{pp29} %
\newcommand{\BenchSide}{left} %
\newcommand{\BenchViewAz}{25} %
\newcommand{\BenchViewEl}{20} %
\newcommand{\NPublishedPinnae}{116} %
\newcommand{\NPublishedPoints}{23\,780} %
\newcommand{\MethodEarSubject}{pp70} %
\newcommand{\MethodEarSide}{right} %
\newcommand{\MethodEarSpreadLandmark}{25} %
\newcommand{\MethodEarSpreadSMM}{3.25} %
\newcommand{\SurfTrainLastLoMM}{0.81} %
\newcommand{\SurfTrainLastHiMM}{0.92} %
\newcommand{\SurfHeldLastLoMM}{1.92} %
\newcommand{\SurfHeldLastHiMM}{2.11} %
\newcommand{\EmphAcrossRelPct}{32} %
\newcommand{\EmphAcrossRelCI}{29--35} %
\newcommand{\EmphAlongRelPct}{17} %
\newcommand{\EmphAlongRelCI}{13--20} %
\newcommand{\EmphAcrossRelOuterPct}{35} %
\newcommand{\EmphAcrossRelConchaPct}{34} %
\newcommand{\EmphAcrossRelInnerPct}{36} %
\newcommand{\EmphAcrossRelFossaPct}{13} %
\newcommand{\EmphAcrossRelFossaCI}{4--21} %
\newcommand{\EmphAcrossAbsMM}{0.30} %
\newcommand{\EmphAlongAbsMM}{0.27} %
\newcommand{\EmphCorrLandmark}{0.98} %
\newcommand{\EmphCosine}{0.86} %
\newcommand{\EmphSigTotal}{39} %
\newcommand{\EmphSigSurf}{13} %
\newcommand{\EmphSigImage}{26} %
\newcommand{\EmphSigChance}{10} %
\newcommand{\EmphSigFDR}{8} %
\newcommand{\EmphSurfOuterRange}{34--41} %
\newcommand{\EmphOracleLandmarkDiffThree}{\ensuremath{+0.017}} %
\newcommand{\EmphOracleLandmarkCIThree}{\ensuremath{[+0.004,\,+0.030]}} %
\newcommand{\EmphMidpointDiffThree}{\ensuremath{-0.001}} %
\newcommand{\EmphMidpointCIThree}{\ensuremath{[-0.009,\,+0.006]}} %
\newcommand{\EmphOracleEarDiffThree}{\ensuremath{-0.011}} %
\newcommand{\EmphOracleEarCIThree}{\ensuremath{[-0.027,\,+0.004]}} %

\newcommand{\vect}[1]{\mathbf{#1}}

\renewcommand{\floatpagefraction}{0.75}
\renewcommand{\dblfloatpagefraction}{0.75}

\makeatletter
\newcommand*{\captionof}[1]{\def\@captype{#1}\caption}
\makeatother

\begin{document}

\title{Estimation of Dense Pinna Landmarks\\
from 3D Head Meshes}

\author{\IEEEauthorblockN{Zhenxian Li\IEEEauthorrefmark{1}, Yi Zhu\IEEEauthorrefmark{2} and
Yuanyuan Bao\IEEEauthorrefmark{3}}
\IEEEauthorblockA{\IEEEauthorrefmark{1}LVA, UR677, INSA Lyon, France\\
Corresponding author: zhenxian.li@insa-lyon.fr}
\IEEEauthorblockA{\IEEEauthorrefmark{2}CREATIS, UMR5220, U1294, INSA Lyon, France}
\IEEEauthorblockA{\IEEEauthorrefmark{3}ELICO, UR4147, Universit\'e Claude Bernard Lyon 1, France}}

\IEEEaftertitletext{%
\vspace{-0.3\baselineskip}%
{\centering\includegraphics{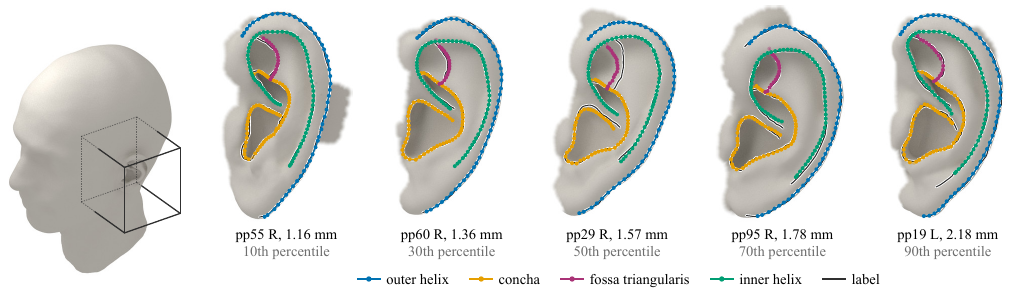}\par}%
\vspace{0.2\baselineskip}%
\captionof{figure}{Dense pinna landmarks estimated on 3D head scans of HUTUBS, out of fold. Left: the head scan of
\TeaserHead, whose \TeaserHeadSide{} pinna is the last on the right, with the fixed box that cuts it out. Right: the five pinnae whose error is
nearest to the 10th, 30th, 50th, 70th and 90th percentiles of the error of the estimator over the \NEars{} pinnae,
with that error below each. Dots joined per contour: the \NLandmarks{} estimated landmarks on the outer helix
(blue), the concha (orange), the fossa triangularis (purple) and the inner helix (green); thin dark lines: the
labels; R: a right ear, mirrored into a left ear. Over all pinnae the estimator reaches \MainErrMM~mm (95\,\%
interval \MainCILo--\MainCIHi), against \StageAErrMM~mm for a dense shape-model fit.}%
\label{fig:teaser}%
\vspace{0.6\baselineskip}}

\maketitle

\begin{abstract}
Pipelines that compute individual head-related transfer functions (HRTFs) from 3D head scans use pinna
landmarks for anthropometry, parametric pinna models and mesh processing. We present an estimator for the
dense 205-point scheme of Fantini et al.\ on 3D head meshes. It fits a dense shape model as a prior, refines it
with a DiffusionNet on the ear mesh and with heatmap networks on multi-view depth renders, and fuses the two
estimates. As we know of no public benchmark for dense pinna landmarks on 3D meshes, we evaluate it on one
built from public data: we lift the published labels from lateral depth images of the HUTUBS head meshes onto
the meshes, and fix five subject folds, a metric that separates the error along a contour from the error
across it, and six baselines. In subject-level cross-validation on \NSubjects{} subjects, the estimator
reaches \MainErrMM~mm (95\,\% subject-bootstrap interval \MainCILo--\MainCIHi~mm). The
shape-model fit, an active shape model, a PointNet++-style regression and a single-view network reach
\StageAErrMM, \ASMErrMM, \PointNetErrMM{} and \SingleViewErrMM~mm. In registered ablations, three elements of
the design brought at most \AblPoolGainAbsMM~mm. Of the squared error, \MainAlongSqPct\,\% lies along the
contours. To check what this error does to the HRTF, we warp \NStudyEars{} real scans, selected across the error
range without the \NEarsAboveStudyMax{} largest errors, by their out-of-fold residuals and simulate them with the
boundary-element method: the HRTF changes by a median of \StudyChangeFullMedDB~dB (range \StudyChangeFullLoDB--\StudyChangeFullHiDB) and its first
notch moves by \StudyNOneFullMedPct\,\%, against \RefBetweenSimMedDB~dB and \RefBetweenNOneMedPct\,\% between
subjects. We release the code, lifted labels, folds, out-of-fold predictions, trained models and simulation
results.
\end{abstract}


\section{Introduction}
\label{sec:intro}

Individual head-related transfer functions (HRTFs) can be computed from 3D head scans. The pipelines that do
so use pinna landmarks in three ways: to measure anthropometric
features~\cite{brinkmann2019hutubs,fantini2024smc}, to fit parametric pinna
models~\cite{stitt2021sensitivity,perfler2025bezierppm,pausch2026mesh2ppm}, and to prepare the mesh for a
boundary-element simulation, which is aligned on the ear-canal entrances and excited
there~\cite{brinkmann2023mesh2hrtf}. For anthropometry, Fantini et al.\ defined a dense scheme of
205 points on four contours of the pinna and annotated it by hand on lateral depth images rendered from the
HUTUBS head meshes~\cite{fantini2024smc,fantini2024data}.

\begin{figure*}[!t]
\centering
\includegraphics{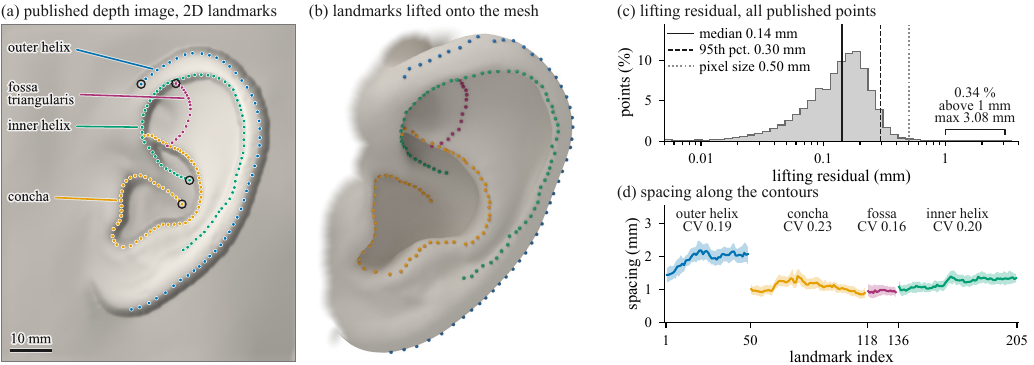}
\caption{The benchmark labels. (a)~Published lateral depth image~\cite{fantini2024data} of the \BenchSide{} ear of
\BenchSubject, the benchmark pinna closest to the mean shape ($140 \times 160$ pixels of about 0.5~mm, drawn as a
shaded relief), with its \NLandmarks{} annotated points at their image positions on the outer helix
(\NOuterHelix{} points, blue), the concha (\NConcha, orange), the fossa triangularis (\NFossa, purple) and the inner
helix (\NInnerHelix, green); rings mark the first point of each contour. (b)~The same points lifted onto the HUTUBS
mesh of the pinna, where they are the labels of the benchmark, seen from \BenchViewAz$^\circ$ in front of the
lateral direction and \BenchViewEl$^\circ$ above it. (c)~Lifting residual over all \NPublishedPoints{} points of the
\NPublishedPinnae{} published pinnae: the distance from a published point, taken at its image position and at the
depth of the nearest pixel, to the closest point of the mesh surface. (d)~Spacing of consecutive points along each
contour in the image plane, against the index of the point (the rings in (a) are points 1, 50, 118 and 136):
median (line) and interquartile range (band) over the \NEars{} pinnae of the benchmark; CV, the coefficient of
variation of the spacing along a contour, median over the pinnae. Only the ends of a contour are anatomical points.
Between them the spacing is not uniform, and its profile is shared by the pinnae on the outer helix, the concha
and the inner helix but not on the fossa triangularis (Section~\ref{sec:labels}).}
\label{fig:bench}
\end{figure*}

The published 3D ear landmark detectors locate sparse points (Section~\ref{sec:related}), and the dense
public labels are 2.5D positions on depth images. We are not aware of a benchmark that evaluates a dense
contour scheme in 3D on public head meshes, with released labels and fixed subject folds.

\begin{figure*}[!t]
\centering
\includegraphics{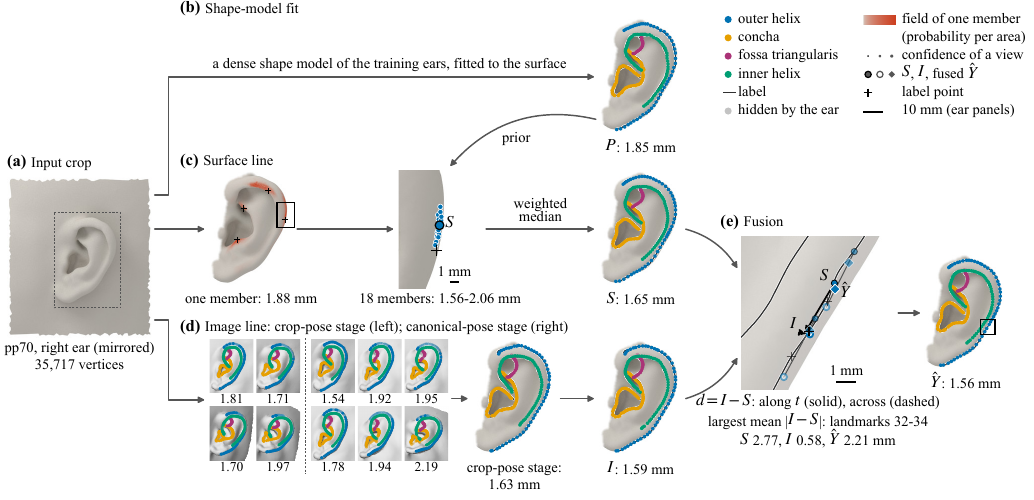}
\caption{The estimator on one pinna, the \MethodEarSide{} ear of \MethodEarSubject, mirrored into a left ear. Every
panel shows an actual out-of-fold output with its error in mm. The pinna is the typical one: its errors at the four
stages lie closest to the medians over the \NEars{} pinnae. (a)~Crop of the head mesh. (b)~Shape-model fit: a dense
shape model of the training ears is fitted to the surface and gives the prior~$P$. (c)~Surface line: the per-vertex fields of
one of the \NMembers{} DiffusionNet members for four landmarks, one per contour, and the estimates of all members
for landmark~\MethodEarSpreadLandmark, which spread along the rim. Their weighted geometric median with the prior,
$S$, can therefore lie well apart from the label (\MethodEarSpreadSMM~mm here). (d)~Image line: each of the
\NGroups{} view groups, one network on one view, predicts every landmark with a confidence (marker area). Four
groups work in the crop pose (the crop-pose stage) and six in the canonical pose set by the merged estimate of these
four (the canonical-pose stage); merged, the groups give~$I$. (e)~Fusion: the difference $d = I - S$ is split along and across the contour, and each
part is weighted per landmark, giving the estimate~$\hat{Y}$. The close-up shows the three consecutive landmarks
of one contour where the two lines disagree most (largest mean $|I - S|$, a choice that does not use the labels),
with arrows for the middle one, the label as a line and the errors of the three landmarks below.}
\label{fig:method}
\end{figure*}

We describe an estimator for this dense scheme on 3D head meshes (Fig.~\ref{fig:teaser}) and evaluate it on
a benchmark that we build from public data. The benchmark
(Fig.~\ref{fig:bench}) lifts the labels of Fantini et al.\ onto the HUTUBS meshes and splits the \NSubjects{}
subjects into five fixed folds. Its metric separates the error along a contour from the error across it, and
six baselines and learning curves are reported with the code. The estimator (Fig.~\ref{fig:method}) fits a
dense shape model to the pinna surface to obtain a prior and refines the prior in two parallel lines: a
surface line of networks on the ear mesh and an image line of heatmap networks on multi-view depth renders. It
then fuses the two results. Finally, to check whether the remaining error matters for the HRTF, we warp real
scans by the residual error of the estimator and simulate them with the boundary-element method.

The paper makes three contributions. First, it describes a complete estimator for dense 3D pinna landmarks,
which reaches \MainErrMM~mm on \NEars{} pinnae
(95\,\% subject-bootstrap interval \MainCILo--\MainCIHi~mm). The shape-model fit reaches \StageAErrMM~mm, the
active shape model (ASM) and the PointNet++-style baselines \ASMErrMM{} and \PointNetErrMM~mm, and a
single-view network \SingleViewErrMM~mm. Three elements of the design, fixed before any network was trained,
brought at most \AblPoolGainAbsMM~mm in registered ablations. Second, to evaluate the estimator, the paper
provides what is, to our knowledge, the first public benchmark for dense 3D pinna landmarks. Third, it describes
the error of the estimator and evaluates the effect of this error on the HRTF. Of the squared error,
\MainAlongSqPct\,\% lies along the contours, the direction in which the repeated annotations of three published pinnae also differ
most. On \NStudyEars{} scans selected across the error range,
without the \NEarsAboveStudyMax{} largest errors, warping a pinna by the residual of the estimator changes its simulated
HRTF by \StudyChangeFullMedDB~dB (median) and moves its first median-plane notch by \StudyNOneFullMedPct\,\%,
against \RefBetweenSimMedDB~dB and \RefBetweenNOneMedPct\,\% between subjects.

Section~\ref{sec:data} describes the data and the benchmark, Section~\ref{sec:method} the estimator, and
Sections~\ref{sec:exp} and~\ref{sec:acoustics} its geometric and acoustic evaluation.

\section{Related work}
\label{sec:related}

\emph{Pinna landmarks on images.} In computer vision, ear landmarks are annotated on photographs. Zhou and
Zafeiriou placed 55 points on ear images collected in the wild~\cite{zhou2017ears}. For single-view
reconstruction, the same 55 points were annotated on 2000 photographs, and a separate set of 112 ear scans was
collected~\cite{huang2023audioear}.
For HRTF individualisation, Fantini et al.\ worked on lateral depth images rendered from the HUTUBS meshes.
They first fitted an active shape model of 100 points~\cite{fantini2021i3da} and later annotated 205 points by
hand along four contours, from which they measured 48 anthropometric parameters~\cite{fantini2024smc}. All
these schemes are defined on 2D images. We use the 205-point scheme but estimate it on the 3D scan and
evaluate it in 3D.

\emph{3D ear landmarks and morphable models.} The published 3D ear landmark detectors locate sparse points.
O'Sullivan and Zafeiriou~\cite{osullivan2020ear} found 14 points in ear point clouds with PointNet++ features,
per-point classification and offsets, on about 360 ears from several sources, most of them not public. Lei et
al.~\cite{lei2016ear} located 18 landmarks on the 3D profile range scans of three publicly available UND
collections. Morphable ear models give dense correspondence. Zolfaghari et
al.~\cite{zolfaghari2016morphable} built theirs by matching surfaces without landmarks, Dai et
al.~\cite{dai2018ear} used the 2D scheme of Zhou and Zafeiriou, and Ploumpis et al.~\cite{ploumpis2020uhm}
annotated 3D landmarks by hand. Our shape-model fit uses a model of this kind. A public technical
report~\cite{rassam2026pinna} describes an estimator of an ordered set of pinna landmarks on 3D head scans and
reports that about 80\,\% of its squared error lies along the contours, consistent with the error structure of
Section~\ref{sec:structure}. We could not find its evaluation labels in a public release. None of these
studies provides a public benchmark for a dense landmark scheme on 3D scans.

\emph{Parametric pinna models.} Stitt and Katz~\cite{stitt2021sensitivity} drove a parametric pinna model with
control points measured by hand on photographs of 41 ears and varied it to measure the sensitivity of
simulated HRTFs. BezierPPM~\cite{perfler2025bezierppm} describes the pinna by cubic B\'ezier curves and concave
deformations and was fitted by hand to real ears. Mesh2PPM~\cite{pausch2026mesh2ppm} predicts the parameters
of BezierPPM from multi-view renders with a vision transformer. It was trained and evaluated on synthetic
ears only, and its authors note that parametric pinna models often rely on characteristic landmarks. We
predict landmarks on real scans.

\emph{Multi-view and generic 3D landmark detection.} Deep-MVLM~\cite{paulsen2018multiview} renders a facial
scan from 100 random directions, detects the landmarks in every view with one heatmap network, and finds each
3D landmark by a least-squares fit to the view rays with RANSAC selection of outliers. It is the closest
precedent of our image line.
The image line instead uses ten fixed views with one network each, lifts every detection with the rendered
depth plus a predicted offset, merges the views by a weighted geometric median, and adds a canonical-pose
stage. Detectors on point clouds~\cite{bastico2026lmpt,zhang2026hpoint103} and heatmap regression in medical
images~\cite{payer2019scn} target 11 to 37 landmarks per object. A dense scheme along open contours behaves
differently, because the surface fixes a point across its contour more firmly than along it
(Section~\ref{sec:structure}).

\emph{HRTF relevance of pinna geometry.} The median-plane notches of the HRTF follow reflections on the
contours of the pinna~\cite{spagnol2013relation}. Sensitivity studies perturb parametric
ears~\cite{stitt2021sensitivity} or coarsen real meshes~\cite{ziegelwanger2015numerical}. Pinnae fitted by
hand have also been put back into real heads and simulated~\cite{pollack2021i3da,pollack2022ica} with Mesh2HRTF
and its solver NumCalc~\cite{ziegelwanger2015mesh2hrtf,brinkmann2023mesh2hrtf,kreuzer2024numcalc}. We found no study
that applies the residual of an automatic landmark estimator to real scans and compares the result with the
measured and simulated HRTFs of the same subjects. Our acoustic evaluation of the estimator does this on
HUTUBS~\cite{brinkmann2019hutubs} and, as in~\cite{middlebrooks1999individual}, takes the spectral distance
between subjects as the scale.

\emph{Datasets.} Several corpora pair HRTFs with anthropometry or 3D geometry.
CIPIC~\cite{algazi2001cipic} has anthropometry and measured HRTFs, and 3D3A~\cite{sridhar2017database} has
scans and measured HRTFs. SYMARE~\cite{jin2014symare} has meshes with measured and simulated HRTFs of 61
listeners, and later ear-modelling work used the scans of ten of them~\cite{osullivan2020ear,ploumpis2020uhm}.
The SONICOM dataset~\cite{engel2023hrtf} and its extension~\cite{poole2025extended} have head scans %
and measured HRTFs and, for part of the subjects, simulated HRTFs; neither releases landmark annotations.
WiDESPREaD~\cite{guezenoc2020widespread} has 1005 synthetic ears drawn from a model of
119 scans, with simulated pinna-related transfer functions. HUTUBS~\cite{brinkmann2019hutubs} has head meshes
and measured and simulated HRTFs, and the labels of Fantini et al.~\cite{fantini2024data} add dense public
pinna landmarks. We found no other public corpus with all four.

\section{Data and benchmark}
\label{sec:data}

\subsection{Head meshes}
\label{sec:meshes}

HUTUBS~\cite{brinkmann2019hutubs} publishes \NMeshes{} head meshes under CC BY 4.0, together with measured and
simulated HRTFs of the same subjects. Each mesh holds the head and the neck, closed and in one piece. Its frame
has $x$ towards the nose, $y$ towards the left ear and $z$ up, with the origin between the ear canals, on which
the heads were aligned. In the pinna window, the median edge length of a mesh lies between \EdgeLenMinMM{} and
\EdgeLenMaxMM~mm. Two meshes are copies of the FABIAN head-and-torso simulator (pp01 and pp96), and pp88, a
repeated measurement of the subject pp22, has a mesh identical to that of pp22. The benchmark leaves out pp01,
pp96 and pp88 and uses the other \NSubjects{} subjects, pp22 included, with their \NEars{} pinnae. The meshes
are used as published, scaled from metres to millimetres. The study is a secondary analysis of these published data and of the published
annotations of Section~\ref{sec:labels}. No participants were recruited and no new measurements were made.
Both sources are released under the Creative Commons Attribution 4.0 licence, and the derived labels modify
them by lifting the annotations onto the meshes.

\subsection{Landmark scheme and labels}
\label{sec:labels}

Fantini et al.~\cite{fantini2024smc} annotated \NLandmarks{} points on each pinna along four open contours:
the outer helix (\NOuterHelix{} points), the outline of the concha (\NConcha), the fossa triangularis
(\NFossa) and the inner helix (\NInnerHelix). They worked on lateral depth images of $140 \times 160$
pixels of about 0.5~mm, rendered from the HUTUBS meshes with right ears mirrored (Fig.~\ref{fig:bench}a). The images and the annotations are
public~\cite{fantini2024data}, and we used version 12698286 of the record. Only the contour ends are
anatomical points, and the scheme describes the others as evenly spaced. In the published labels, however,
the spacing varies along a contour (Fig.~\ref{fig:bench}d). Per contour, the median coefficient of variation
over ears is \SpacingCVMin--\SpacingCVMax. On the outer helix, the concha and the inner helix the profile of
the spacing is shared across ears: computed on two halves of the ears, the mean profiles correlate at
\SpacingSplitRLo--\SpacingSplitRHi. On the fossa triangularis they do not (\SpacingSplitRFossa). Every system
therefore chooses its resampling inside the training folds (Section~\ref{sec:post}).

To lift the labels, we reproduce the published images from the meshes with the published rendering steps.
Each published point is taken at its image position and at the depth of the nearest pixel, and the label is
the point of the mesh surface closest to it (Fig.~\ref{fig:bench}b). The residual of this lift has a median of
\LiftResidMedianMM~mm and a 95th percentile of \LiftResidPNinetyFiveMM~mm, and \LiftResidAboveOnePct\,\% of the
points lie more than 1~mm from the surface (Fig.~\ref{fig:bench}c). The labels nevertheless remain 2.5D annotations in origin. A point
on a rim sits where the annotator saw it from the side, and the lateral renders of the image line
(Section~\ref{sec:image}) are close to the annotated images.

Three pinnae carry a second annotation of the same image: pp88 repeats pp22 on both sides, and pp96 repeats
pp01 on the right, the meshes being byte-identical. After the same lift, the distance between the two
annotations shows how far two annotations of one image differ (Section~\ref{sec:repeat}). The source does not
say who made them. The second annotations are never used for training or testing.

\subsection{Protocol and metrics}
\label{sec:protocol}

The \NSubjects{} subjects are split into \NFolds{} fixed folds of \NSubjPerFold{}, with both ears of a subject
in one fold. Unless stated otherwise, every accuracy in Sections~\ref{sec:exp} and~\ref{sec:acoustics} is out of
fold. The error of a
prediction is the Euclidean distance to the label in mm, averaged over the \NLandmarks{} landmarks and then
over ears, and also given per contour. Each error vector is split into its component along the true contour
and the remainder across it, and the mean length of each part is reported. The tangent is the unit tangent of
the labelled contour at the landmark, by central differences and one-sided at the contour ends, and the
acoustic evaluation uses the same split. The unit of
inference is the subject, as the mean of its two ears. Intervals are percentile intervals of a subject
bootstrap with \NBoot{} resamples. Two systems are compared by their paired difference on subjects, together
with the number of subjects and of folds on which the new system is better. The recipes, the alternatives to
be tested and the decision rules were written into a registry in the repository of the code
(\texttt{experiments/REGISTRY.md}) before the networks were trained, and later changes are recorded there with
their dates. We call these entries registered, although the registry is not an external preregistration. A
registered alternative replaces the base recipe only if at least four of the five folds improve and the
90\,\% interval of the paired difference excludes zero.

The baselines are the mean training shape, a rigid template, a rigid mean surface, an ASM on lateral depth
images, a PointNet++-style regression and a single-view heatmap network (Appendix~\ref{app:baselines}).

\section{The estimator}
\label{sec:method}

The estimator maps a head mesh to \NLandmarks{} landmarks per ear (Fig.~\ref{fig:method}). The shape-model fit
adapts a dense shape model to the pinna surface and gives a prior. The surface line refines the prior with
DiffusionNet~\cite{sharp2022diffusionnet} on the ear mesh. The image line runs heatmap networks on
orthographic depth renders. A repair step replaces failed priors, and the two lines are fused per landmark
with separate weights along and across the contour.

Three elements of this design were fixed before any network was trained and are evaluated by registered
ablations in Section~\ref{sec:ablation}: the canonical-pose frame of the surface line
(Section~\ref{sec:surface}), the geometric median with distances pooled per contour
(Section~\ref{sec:median}) and the directional fusion (Section~\ref{sec:fusion}). We count the network types,
heads, synthetic pretraining, snapshot averaging and decoders as engineering choices. The architectures and
training settings of the networks were registered before any of them was trained and were not tuned on
HUTUBS. The recipe of the shape-model fit had been cross-validated once before, and the grid of the ASM
baseline was widened after pilot runs (Appendix~\ref{app:baselines}). Appendix~\ref{app:settings} lists all
settings.

\subsection{Crop and frame}
\label{sec:crop}

The input is a head mesh in millimetres in the HUTUBS frame (Section~\ref{sec:meshes}). The estimator does not
align a head of arbitrary pose or locate its ear canals, so a scan from elsewhere must first be brought into
this frame. Each ear is cut from its head by a fixed box in the head frame: the window of the published depth
images, widened by 10~mm, with $30 \le |y| \le 130$~mm. The box does not depend on the labels. Right ears are mirrored
in $y$ and their face order is reversed to keep the normals outwards, so that every later step sees left ears
in one crop frame.

\subsection{Shape-model fit}
\label{sec:stagea}

In every fold, the shape-model fit, which the code calls stage~A (\texttt{scripts/stage\_a/}), takes as its
template the training ear whose labels lie closest to the Procrustes mean of the training
labels~\cite{gower1975procrustes}. The template is decimated to 4000 faces, and its labels are embedded in its
surface by barycentric coordinates. It is registered to every training ear by optimal-step
non-rigid iterative closest point (ICP) registration~\cite{amberg2007nicp} with an added landmark term, which
pulls each template landmark onto its
label (Appendix~\ref{app:settings}). This term fixes the correspondence along the surface, which the surface
distance leaves free. After Procrustes alignment, a principal component analysis of the registered vertex
sets gives a dense model $\vect{V}(\vect{b}) = \boldsymbol{\mu} + \boldsymbol{\Phi}\vect{b}$ with $K = 60$ components and
variances $\sigma_k^2$.

An unseen ear is fitted without labels. The fit starts from the average pose of the training ears, refined
by rigid ICP, and then alternates between correspondences, coefficients $\vect{b}$ and a rigid pose
$(\vect{R}, \vect{t})$. Model vertex $i$, at $\vect{x}_i$, takes as its correspondence the target vertex $c(i)$,
among its 12 nearest, that minimises $\lVert \vect{x}_i -
\vect{y}_c \rVert + \lambda_\kappa \lvert \kappa(\vect{y}_c) - \bar\kappa_i \rvert$. Here $\kappa$ is the
smoothed and standardised mean curvature of the target, computed from the cotangent
Laplacian~\cite{pinkall1993cotan,meyer2003discrete}, $\bar\kappa_i$ is its mean at vertex $i$ over the
registered training ears, and $\lambda_\kappa = 8$. The annotated contours run along rims and ridges of high
curvature, and the curvature term keeps the fit from sliding along them. The coefficients then minimise
\begin{equation}
\sum_i w_i \big\lVert \boldsymbol{\mu}_i + \boldsymbol{\Phi}_i \vect{b} - \vect{R}^\top
(\vect{y}_{c(i)} - \vect{t}) \big\rVert^2 + \sum_k b_k^2 / \sigma_k^2 ,
\label{eq:fit}
\end{equation}
where $w_i \in \{0, 1\}$ drops unreliable correspondences. Each coefficient $b_k$ is clipped to $\pm 3\sigma_k$,
the pose follows by Procrustes alignment, and the components are released in stages of 10, 20, 40 and 60.
Since many shapes explain the same surface, a close fit can still misplace the landmarks. A ridge
regression~\cite{hoerl1970ridge}, learned on the training ears, therefore maps the fitted coefficients to the
labels in the model frame, and the fitted pose maps the result onto the ear. After the post-processing (Section~\ref{sec:post}), this is the prior $P$ (Fig.~\ref{fig:method}b).

\subsection{Surface line}
\label{sec:surface}

\emph{Network.} A member is a DiffusionNet~\cite{sharp2022diffusionnet} of four blocks of width 128 on the
ear mesh at full resolution. Each block diffuses every channel $\vect{h}$ for a learned time $t$,
\begin{equation}
\vect{h} \mapsto \boldsymbol{\Psi}\, \mathrm{diag}\big(e^{-t\lambda_1}, \dots, e^{-t\lambda_k}\big)\,
\boldsymbol{\Psi}^\top \vect{M} \vect{h} ,
\label{eq:diffusion}
\end{equation}
with the first $k = 128$ eigenpairs $(\lambda_j, \boldsymbol{\psi}_j)$ of $\vect{L}\boldsymbol{\psi} =
\lambda\vect{M}\boldsymbol{\psi}$, where $\vect{L}$ is the cotangent Laplacian and $\vect{M}$ holds the lumped
vertex areas. The block then forms learned inner products of tangent-plane gradients, which tell the
direction along a ridge from the direction across it, and mixes the channels with a per-vertex multilayer
perceptron (MLP). $\vect{M}$, $\lambda_j$,
$\boldsymbol{\Psi}$ and two sparse gradient matrices $\nabla$ are computed once per ear and cached. The inputs
are the centred position, the normal and the curvature feature.

\emph{Families.} A member is one network trained with one seed, and a family is a recipe shared by the
members of several seeds. Six families differ in what a member reads and how it is trained. Scratch members read only
the geometry and place each landmark by a mass-weighted soft-argmax~\cite{sun2018integral,nibali2018numerical}
of per-vertex logits over the whole surface (Fig.~\ref{fig:method}c). The hm family adds a heatmap loss on the logits. Pre members also
read the prior, as one Gaussian bump per landmark, and regress a bounded offset from it. They start from
weights pretrained on synthetic ears (Section~\ref{sec:fewears}). The
families canon, canhm and canpre repeat these three recipes in the canonical pose. All six use the Huber loss~\cite{huber1964robust} of the landmark distance.

\emph{Canonical pose.} A canonical member rotates every ear about its vertex centroid $\vect{c}$,
by the rotation that best aligns the centred prior of the ear with the Procrustes mean of the priors of the
training ears. The pose is thus set without the label of the ear, and the predictions are rotated back. Because
$\vect{L}$, $\vect{M}$ and the eigenpairs are intrinsic, and the gradient operators live in tangent frames
that move with the surface, the cached operators serve as they are.

\emph{Training.} A member trains for 100 epochs, one ear per step, with AdamW~\cite{loshchilov2019adamw}, a
cosine schedule~\cite{loshchilov2017sgdr} and the augmentation and weight averaging of
Section~\ref{sec:fewears}. Six families and \NSeeds{} seeds give \NMembers{} members. Each member has one model
per fold and one model trained on all ears.

\subsection{Combination of the members}
\label{sec:median}

The members and the prior are combined landmark by landmark. Source $m$ has the weight $w_{ml} \propto f_m\,
e_{ml}^{-p}$, normalised over the sources. Here $e_{ml}$ is its mean out-of-fold error at landmark $l$ on the
training folds, and $f_m$ is one over the number of sources in its family, which offsets the size of a family
before the errors weight its members. The prior is a family of its own. Starting from the weighted mean, the
combination iterates
\begin{equation}
\vect{x}_l \leftarrow \frac{\sum_m (w_{ml} / \tilde{d}_{ml})\, \vect{X}_{ml}}{\sum_m w_{ml} / \tilde{d}_{ml}} ,
\label{eq:weiszfeld}
\end{equation}
where $\vect{X}_{ml}$ is the estimate of source $m$. With landmark pooling, $\tilde{d}_{ml} = \lVert
\vect{X}_{ml} - \vect{x}_l \rVert$, and~\eqref{eq:weiszfeld} is the Weiszfeld iteration~\cite{weiszfeld1937}
for the weighted geometric median. With contour pooling, $\tilde{d}_{ml}$ is the root-mean-square distance
$\big( |C(l)|^{-1} \sum_{l' \in C(l)} \lVert \vect{X}_{ml'} - \vect{x}_{l'} \rVert^2 \big)^{1/2}$ over the
contour $C(l)$ of the landmark, so that a member which slides along a contour loses weight on the whole
contour. This variant couples the landmarks of a contour and is no longer a geometric median of each landmark.
The exponent $p \in \{0, 4, 8, 12, 16\}$ and the pooling are chosen by leave-one-fold-out inside the training
folds, and Section~\ref{sec:ablation} compares the two poolings.

\subsection{Image line}
\label{sec:image}

\emph{Renders and networks.} A view turns the ear about the centre of the crop box, first by $\theta$ about
the vertical axis and then by $\varphi$ about the front--back axis, and looks at it from $+y$. Each pixel of
0.5~mm holds the depth and the normal of the outermost surface sample. A group is one network on one view,
either a ResNet-34~\cite{he2016resnet} encoder with a U-Net decoder~\cite{ronneberger2015unet} or an
HRNet-W32~\cite{sun2019hrnet}, initialised with ImageNet weights~\cite{deng2009imagenet}. For every landmark
the network predicts a heatmap, trained against a Gaussian target with a soft-argmax
term~\cite{nibali2018numerical}, and a map of depth offsets. It trains for 3000 steps of 16 renders with AdamW,
a one-cycle schedule~\cite{smith2019onecycle} and the augmentation of Section~\ref{sec:fewears}. The one
registered alternative, cutout with a probability of 0.2, is decided by the adoption rule. Positions are
decoded by an intensity-weighted centroid around the peak or by distribution-aware decoding (DARK)~\cite{zhang2020dark}. They are lifted to 3D with
the rendered depth at that position plus the predicted offset, which moves a rim seen at grazing incidence to
its own depth.

\emph{Two stages and combination.} In the crop-pose stage, four groups render the ear in the crop frame, and
their combination gives a first estimate. From it follows a similarity transform, with scale, onto the
Procrustes mean of the out-of-fold estimates of the crop-pose stage on the training ears. In the
canonical-pose stage, six more groups render the ear in this canonical pose, and their points are moved back
(Fig.~\ref{fig:method}d, Appendix~\ref{app:settings}). The groups are merged by the weighted geometric
median~\eqref{eq:weiszfeld} with landmark pooling and weights $e_{gl}^{-q}$, and the result is projected onto
the surface. A soft fit of a shape model of the training labels was a registered option. It weights each landmark by
the inverse square of the expected error of the merge there (Appendix~\ref{app:settings}), and its number of
components $K$, its penalty and $q$ are chosen by leave-one-fold-out inside the training folds. For the
delivered ten-group line, the selection switched the fit off ($K = \ImageChosenK$) in every fold. For the
combination of the crop-pose stage, it used the fit in \ImageFirstKSixtyFolds{} folds.

\begin{table*}[!t]
\centering
\caption{Landmark error in mm on the \NEars{} pinnae of \NSubjects{} subjects, five-fold cross-validation. The
columns give the mean over ears with its 95\,\% subject-bootstrap interval, the median and 90th percentile over
subjects, the mean per contour (outer helix, concha, fossa triangularis, inner helix), the mean components along
and across the true contour, and the paired difference to the shape-model fit with its 95\,\% interval and the
number of subjects on which the row is better. The best single member (\BestSingleMember) has the lowest out-of-fold error of the \NMembers{} members, a choice
made after the runs. The ASM and the PointNet++-style baselines have limits (Appendix~\ref{app:baselines}).}
\label{tab:main}
\scriptsize
\setlength{\tabcolsep}{3.4pt}
\begin{tabular}{@{}lcccccccccccc@{}}
\toprule
 & & & & & \multicolumn{4}{c}{Per contour} & \multicolumn{2}{c}{Component} & \multicolumn{2}{c}{$\Delta$ to shape-model fit} \\
\cmidrule(lr){6-9}\cmidrule(lr){10-11}\cmidrule(l){12-13}
System & Mean & 95\,\% CI & Median & P90 & Outer & Concha & Fossa & Inner & Along & Across & $\Delta$ [95\,\% CI] & Subj. \\
\midrule
Mean shape                 & \TOneMeanShapeMean & \TOneMeanShapeCI & \TOneMeanShapeMedian & \TOneMeanShapePNinety & \TOneMeanShapeOuterHelix & \TOneMeanShapeConcha & \TOneMeanShapeFossa & \TOneMeanShapeInnerHelix & \TOneMeanShapeAlong & \TOneMeanShapeAcross & \TOneMeanShapeDeltaA{} \TOneMeanShapeDeltaACI & \TOneMeanShapeDeltaASubj \\
Rigid template             & \TOneRigidTemplateMean & \TOneRigidTemplateCI & \TOneRigidTemplateMedian & \TOneRigidTemplatePNinety & \TOneRigidTemplateOuterHelix & \TOneRigidTemplateConcha & \TOneRigidTemplateFossa & \TOneRigidTemplateInnerHelix & \TOneRigidTemplateAlong & \TOneRigidTemplateAcross & \TOneRigidTemplateDeltaA{} \TOneRigidTemplateDeltaACI & \TOneRigidTemplateDeltaASubj \\
Rigid mean surface         & \TOneRigidMeanMean & \TOneRigidMeanCI & \TOneRigidMeanMedian & \TOneRigidMeanPNinety & \TOneRigidMeanOuterHelix & \TOneRigidMeanConcha & \TOneRigidMeanFossa & \TOneRigidMeanInnerHelix & \TOneRigidMeanAlong & \TOneRigidMeanAcross & \TOneRigidMeanDeltaA{} \TOneRigidMeanDeltaACI & \TOneRigidMeanDeltaASubj \\
ASM on depth images        & \TOneASMMean & \TOneASMCI & \TOneASMMedian & \TOneASMPNinety & \TOneASMOuterHelix & \TOneASMConcha & \TOneASMFossa & \TOneASMInnerHelix & \TOneASMAlong & \TOneASMAcross & \TOneASMDeltaA{} \TOneASMDeltaACI & \TOneASMDeltaASubj \\
PointNet++-style regression & \TOnePointNetMean & \TOnePointNetCI & \TOnePointNetMedian & \TOnePointNetPNinety & \TOnePointNetOuterHelix & \TOnePointNetConcha & \TOnePointNetFossa & \TOnePointNetInnerHelix & \TOnePointNetAlong & \TOnePointNetAcross & \TOnePointNetDeltaA{} \TOnePointNetDeltaACI & \TOnePointNetDeltaASubj \\
Single-view heatmap network & \TOneSingleViewMean & \TOneSingleViewCI & \TOneSingleViewMedian & \TOneSingleViewPNinety & \TOneSingleViewOuterHelix & \TOneSingleViewConcha & \TOneSingleViewFossa & \TOneSingleViewInnerHelix & \TOneSingleViewAlong & \TOneSingleViewAcross & \TOneSingleViewDeltaA{} \TOneSingleViewDeltaACI & \TOneSingleViewDeltaASubj \\
Shape-model fit            & \TOneStageAMean & \TOneStageACI & \TOneStageAMedian & \TOneStageAPNinety & \TOneStageAOuterHelix & \TOneStageAConcha & \TOneStageAFossa & \TOneStageAInnerHelix & \TOneStageAAlong & \TOneStageAAcross & -- & -- \\
\midrule
Best single member         & \TOneBestMemberMean & \TOneBestMemberCI & \TOneBestMemberMedian & \TOneBestMemberPNinety & \TOneBestMemberOuterHelix & \TOneBestMemberConcha & \TOneBestMemberFossa & \TOneBestMemberInnerHelix & \TOneBestMemberAlong & \TOneBestMemberAcross & \TOneBestMemberDeltaA{} \TOneBestMemberDeltaACI & \TOneBestMemberDeltaASubj \\
Surface line               & \TOneSurfaceMean & \TOneSurfaceCI & \TOneSurfaceMedian & \TOneSurfacePNinety & \TOneSurfaceOuterHelix & \TOneSurfaceConcha & \TOneSurfaceFossa & \TOneSurfaceInnerHelix & \TOneSurfaceAlong & \TOneSurfaceAcross & \TOneSurfaceDeltaA{} \TOneSurfaceDeltaACI & \TOneSurfaceDeltaASubj \\
Image line                 & \TOneImageMean & \TOneImageCI & \TOneImageMedian & \TOneImagePNinety & \TOneImageOuterHelix & \TOneImageConcha & \TOneImageFossa & \TOneImageInnerHelix & \TOneImageAlong & \TOneImageAcross & \TOneImageDeltaA{} \TOneImageDeltaACI & \TOneImageDeltaASubj \\
Estimator (fused)          & \TOneFusedMean & \TOneFusedCI & \TOneFusedMedian & \TOneFusedPNinety & \TOneFusedOuterHelix & \TOneFusedConcha & \TOneFusedFossa & \TOneFusedInnerHelix & \TOneFusedAlong & \TOneFusedAcross & \TOneFusedDeltaA{} \TOneFusedDeltaACI & \TOneFusedDeltaASubj \\
\bottomrule
\end{tabular}
\end{table*}

\begin{figure*}[!t]
\centering
\includegraphics{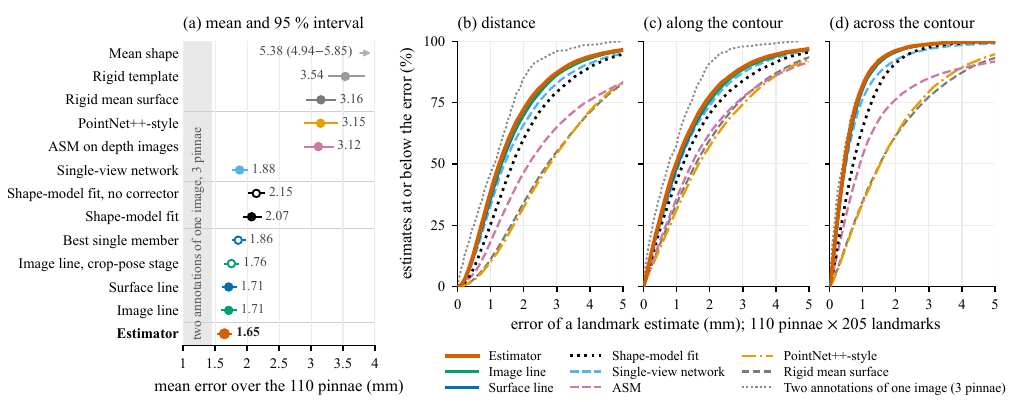}
\caption{Accuracy of all systems, out of fold on \NEars{} pinnae. (a)~Mean error with its 95\,\% subject-bootstrap
interval, from the fixed baselines to the estimator; hollow markers are intermediate outputs (the shape-model fit
without its corrector, the best single member and the crop-pose stage of the image line); grey band: the distance
between the two annotations of the same image on \NRepeatEars{} pinnae, for orientation only. (b)~Cumulative distribution of the
error of all \NLandmarks{}~$\times$~\NEars{} landmark estimates; (c, d)~the same for its component along the true
contour and for the remainder across it; dotted grey: the second annotation of the \NRepeatEars{} pinnae against
the first. Systems separate on the across component, which is \MainAcrossMM~mm for the estimator against
\TOneStageAAcross, \TOneASMAcross{} and \TOnePointNetAcross~mm for the shape-model fit, the ASM and the
PointNet++-style regression. Along the contour the estimator errs more than the two annotations differ (\MainAlongMM{} against
\RepeatAlongMM~mm), and across it about as much (\MainAcrossMM{} against \RepeatAcrossMM~mm).}
\label{fig:results}
\end{figure*}

\subsection{Training with \NTrainEars{} ears per fold}
\label{sec:fewears}

Each fold model learns from only \NTrainEars{} ears, and several parts of the method address this.

\emph{Augmentation.} The surface line rotates every training ear by up to $5^\circ$ about a random axis and scales
it by $s \in [0.92, 1.08]$ about its vertex centroid. The cached operators are rescaled in closed form
(Appendix~\ref{app:scaling}), so the scaling is cheap. The pre and canpre members also perturb the prior they read,
by a rotation of up to $4^\circ$ and Gaussian shifts of 0.4~mm per axis and 0.3~mm per landmark. The image line
draws rotations within $\pm 10^\circ$, scalings within $\pm 8\,\%$, translations within $\pm 4$~mm, depth offsets
within $\pm 2$~mm and depth noise of 0.3~mm, and averages over eight test-time transforms.

\emph{Synthetic pretraining.} The pre and canpre members are pretrained on 2000 synthetic ears per fold, drawn
from the shape model of the fold (Appendix~\ref{app:settings}). The landmarks of a synthetic ear follow exactly
from the template, so the pretraining is a shape augmentation consistent with the labels.

\emph{Local refinement and dense targets.} The pre families refine the prior only locally, by a bounded offset.
The hm families and the image line learn dense per-vertex or per-pixel targets, which give many supervised outputs
per ear.

\emph{Averaging.} Each surface member averages its weights of epochs 50, 60,~\dots, 100~\cite{izmailov2018swa}, so
no epoch is chosen on a test fold. The two lines then combine \NMembers{} members and \NGroups{} view groups.
Section~\ref{sec:main} reports how closely the networks fit their training ears.

\subsection{Repair and directional fusion}
\label{sec:fusion}

The shape-model fit and the image line estimate the landmarks by different procedures, and an unusually large
disagreement between them is taken as the sign of a failed fit, without reading the label of the ear. The
threshold $\tau$ is the median plus five median absolute deviations, on the training folds, of the mean
distance between the prior of an ear and its image-line estimate. When this distance exceeds $\tau$, the prior
is replaced by the image-line estimate. The rule assumes that the fit, not the image line, has failed.

The fusion weights the two lines separately along and across the contour, in case their relative
reliability differs between the two directions. Let $S_l$ and $I_l$ be the two estimates of landmark $l$ (Fig.~\ref{fig:method}e),
$\vect{d}_l = I_l - S_l$, and $\vect{t}_l$ the unit tangent of its contour on $(S + I)/2$, by central
differences and one-sided at the contour ends. The fused landmark is
\begin{equation}
\hat{Y}_l = S_l + w^{\parallel}_l (\vect{d}_l \cdot \vect{t}_l)\, \vect{t}_l
 + w^{\perp}_l \big( \vect{d}_l - (\vect{d}_l \cdot \vect{t}_l)\, \vect{t}_l \big) ,
\label{eq:fusion}
\end{equation}
with $(w^{\parallel}_l, w^{\perp}_l) \in \{0, 0.1, \dots, 1\}^2$. Each landmark takes the pair that minimises
$0.75\, \bar{e}_l(w) + 0.25\, \bar{e}(w)$, where $\bar{e}_l$ is the mean out-of-fold error at $l$ on the
training folds and $\bar{e}$ its mean over all landmarks. This shrinkage keeps landmarks with noisy errors near
the best global pair. The scalar control sets $w^{\parallel} = w^{\perp}$. Over the folds, the fitted tables
average \FusionMeanWAlongLo--\FusionMeanWAlongHi{} along the contour and
\FusionMeanWAcrossLo--\FusionMeanWAcrossHi{} across it. On HUTUBS the directional weights did not improve on
scalar weights or on a fixed $w = 0.5$ (Section~\ref{sec:ablation}).

\subsection{Post-processing and fold honesty}
\label{sec:post}

Every system, the baselines included, ends with the same post-processing, in which the points of each
contour are resampled by a policy and projected onto the surface, twice. The policy is no resampling, uniform
spacing between the contour ends, or the mean relative arc-length positions of the training labels. Because
the published points are not evenly spaced (Section~\ref{sec:labels}), it is chosen per fold and per system
on the other folds. The
two lines enter the fusion projected but not resampled.

No label of a held-out fold is read when its estimate is made (Appendix~\ref{app:settings}), and the code
raises an error if one is. Models and learned positions come from the training labels. Other quantities come
from predictions of the one five-fold run: the member and group weights, the fusion weights, the repair
threshold and the resampling policy from the out-of-fold predictions on the other four folds, the priors that
the pre members read in training from the out-of-fold priors of the training ears, and the references of the
canonical poses from out-of-fold estimates of the training ears. Each of these predictions was made by a model
whose training set included the held-out fold. The evaluation is therefore not fully nested, and its effect
on the reported errors has not been measured.

\section{Landmark accuracy}
\label{sec:exp}
\label{sec:setup}

All systems were evaluated on the same \NFolds{} folds. Comparisons are paired on subjects. A paired
difference is new minus base, in mm, so that negative values favour the new system, and its 95\,\%
subject-bootstrap interval follows in brackets. The registered adoption rule (Section~\ref{sec:protocol})
decides on every registered alternative, without correction for multiple comparisons. For a paired difference, the half
width of the 95\,\% interval depends on the pair, from \MinDetectableDiffMM~mm between the shape-model fit and
the rigid mean surface down to \MinDetectableFusedSurfMM~mm between the estimator and one of its lines. The
evaluation is not fully nested (Section~\ref{sec:post}). As a diagnostic of the fusion tables alone, tables
fitted and scored on the same ears reach \FusionInSampleErrMM~mm, against \MainErrMM~mm when they are fitted on
the other folds. This difference does not measure the bias caused by the shared five-fold run.

\begin{figure*}[!tp]
\centering
\includegraphics{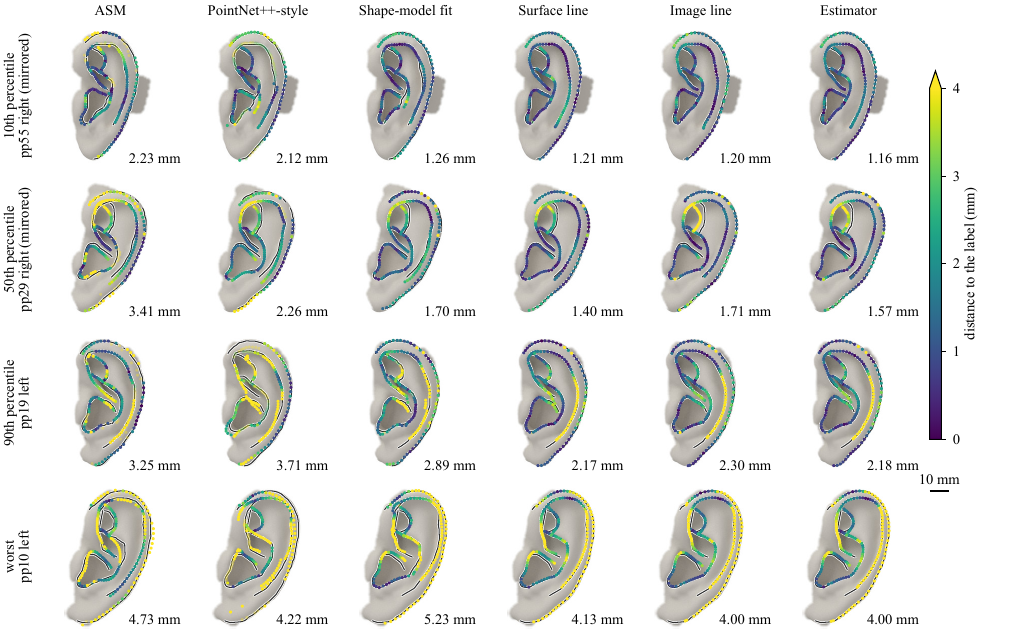}
\caption{The same four pinnae under six systems, all out of fold. Rows: the pinnae whose error of the estimator is
nearest to the 10th, 50th and 90th percentiles over the \NEars{} pinnae, and the worst pinna; right ears are
mirrored into left ears. Columns: the ASM on depth images, the PointNet++-style regression, the shape-model fit,
the surface line, the image line and the estimator. Dots: the \NLandmarks{} estimates, coloured by their own distance to the
label (0--4~mm, from dark purple to yellow, yellow also beyond 4~mm) and faint where the ear hides them in this view;
thin dark line: the label contours; number: the mean error of the pinna. Over all pinnae, the errors of the ASM
and the PointNet++-style regression lie about as much across the contour as along it (along \TOneASMAlong{} and \TOnePointNetAlong~mm, across
\TOneASMAcross{} and \TOnePointNetAcross~mm). Those of the shape-model fit, the two lines and the estimator lie mostly along it
(along \TOneFusedAlong--\TOneStageAAlong~mm, across \TOneFusedAcross--\TOneStageAAcross~mm).}
\label{fig:qualitative}
\end{figure*}

\subsection{Main results}
\label{sec:main}

\begin{table}[!tp]
\centering
\caption{Registered ablations and controls, and two post-hoc controls in the last block, which were not
registered. All comparisons are paired on subjects. The columns give the mean error of the new system, its
difference to the base system (new minus base, so that negative values favour the new system) with the 95\,\%
subject-bootstrap interval, and the subjects (of \NSubjects) and folds (of \NFolds) on which the new system is
better. Surface combinations run as the delivered one, with the repaired prior as a source. Differences are in
mm to 0.001, since several rows lie below 0.01.}
\label{tab:ablation}
\scriptsize
\setlength{\tabcolsep}{2.2pt}
\begin{tabular}{@{}p{0.36\columnwidth}cccc@{}}
\toprule
Comparison (new against base) & New & $\Delta$ [95\,\% CI] & Subj. & Folds \\
\midrule
\multicolumn{5}{@{}l}{\emph{Registered ablations of the three design elements}} \\
Canonical-pose 9 + prior against crop-frame 9 + prior & \TTwoCanonNew & \TTwoCanonDiffThree{} \TTwoCanonCIThree & \TTwoCanonSubj & \TTwoCanonFolds \\
Contour against landmark pooling (\NMembers{} + prior) & \TTwoPoolNew & \TTwoPoolDiffThree{} \TTwoPoolCIThree & \TTwoPoolSubj & \TTwoPoolFolds \\
Directional against scalar fusion & \TTwoDirectionalNew & \TTwoDirectionalDiffThree{} \TTwoDirectionalCIThree & \TTwoDirectionalSubj & \TTwoDirectionalFolds \\
\midrule
\multicolumn{5}{@{}l}{\emph{Registered controls}} \\
Fused against surface line & \TTwoFusedSurfNew & \TTwoFusedSurfDiffThree{} \TTwoFusedSurfCIThree & \TTwoFusedSurfSubj & \TTwoFusedSurfFolds \\
Fused against image line & \TTwoFusedImageNew & \TTwoFusedImageDiffThree{} \TTwoFusedImageCIThree & \TTwoFusedImageSubj & \TTwoFusedImageFolds \\
Pretraining against none (\NControlMembers{} members swapped) & \TTwoPretrainNew & \TTwoPretrainDiffThree{} \TTwoPretrainCIThree & \TTwoPretrainSubj & \TTwoPretrainFolds \\
Cutout 0.2 against base (image line) & \TTwoCutoutNew & \TTwoCutoutDiffThree{} \TTwoCutoutCIThree & \TTwoCutoutSubj & \TTwoCutoutFolds \\
\midrule
\multicolumn{5}{@{}l}{\emph{Post-hoc controls (not registered)}} \\
All \NMembers{} + prior against crop-frame 9 + prior & \TTwoAllVsCropNew & \TTwoAllVsCropDiffThree{} \TTwoAllVsCropCIThree & \TTwoAllVsCropSubj & \TTwoAllVsCropFolds \\
Fixed $w = 0.5$ against directional fusion & \TTwoHalfDirNew & \TTwoHalfDirDiffThree{} \TTwoHalfDirCIThree & \TTwoHalfDirSubj & \TTwoHalfDirFolds \\
\bottomrule
\end{tabular}
\end{table}

The estimator reaches \MainErrMM~mm on the \NEars{} pinnae, with a 95\,\% interval of \MainCILo--\MainCIHi~mm
(Table~\ref{tab:main}, Fig.~\ref{fig:results}). The shape-model fit reaches \StageAErrMM~mm (\StageACILo--\StageACIHi), the ASM on depth images
\ASMErrMM~mm, the PointNet++-style regression \PointNetErrMM~mm, a single-view heatmap network
\SingleViewErrMM~mm (Appendix~\ref{app:baselines}) and the rigid mean surface \RigidErrMM~mm. Paired on subjects, the estimator differs from
the shape-model fit by \TOneFusedDeltaA~mm \TOneFusedDeltaACI, and it is better on \TOneFusedDeltaASubj{} of the
\NSubjects{} subjects and in every fold. The fold means run from \MainFoldLo{} to \MainFoldHi~mm, a spread
larger than the gains of the fusion reported below. Over subjects, the median is \MainMedianSubjMM~mm, the
90th percentile \MainPNinetySubjMM~mm and the worst \MainWorstSubjMM~mm.

\begin{figure*}[!tp]
\centering
\includegraphics{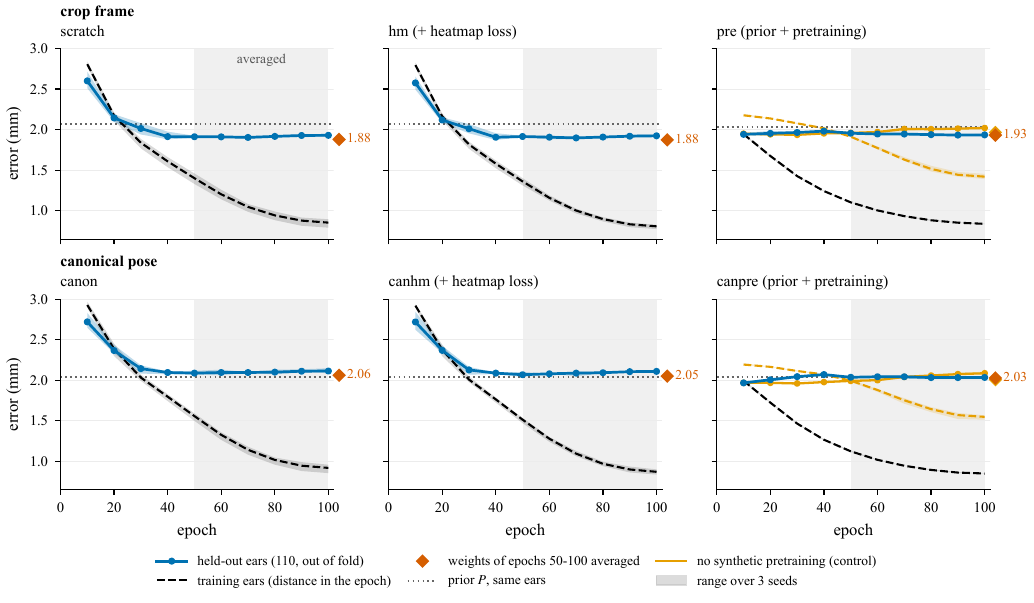}
\caption{Training of the surface line, one panel per family, in the crop frame (top) and in the canonical pose
(bottom). Solid: out-of-fold error on the \NEars{} held-out ears, every 10 epochs. Dashed: mean landmark distance
on the training ears during the logged epoch, with augmentation. Both are means over the \NSeeds{} seeds, and the
bands span the seeds. Shaded: the epochs 50 to 100, whose weights are averaged; diamond and number: the out-of-fold
error of the averaged weights. Dotted: the prior~$P$ of the shape-model fit on the same ears, \PriorErrMM~mm, or
\PriorRepairedErrMM~mm after the repair for the families that use the prior. Orange (pre, canpre): the same recipe from random weights
instead of the synthetic pretraining. No epoch was chosen on these held-out curves.}
\label{fig:training}
\end{figure*}

The ASM and the PointNet++-style regression are close to each other, at \PASMPointNetDiff~mm
\PASMPointNetCI, a difference the data do not resolve, and both are far from the shape-model fit
(Fig.~\ref{fig:qualitative}). Both also have limits (Appendix~\ref{app:baselines}). The ASM settings chosen by
inner cross-validation lie at an end of the registered grid in every fold, and the PointNet++-style network
regresses the landmarks directly instead of using the classification and offsets of the detector whose
backbone it borrows. The comparisons hold for these implementations and their training budgets, and they do
not rank the method families under matched resources. In the shape-model fit, the corrector changes the error by
\PCorrectorDiff~mm \PCorrectorCI. The repair replaced \RepairedEars{} of the \NEars{} priors, with fold
thresholds of \RepairTauLo--\RepairTauHi~mm, and lowered the error of the prior used by the surface line from
\PriorErrMM{} to \PriorRepairedErrMM~mm.

\begin{figure*}[!tp]
\centering
\includegraphics{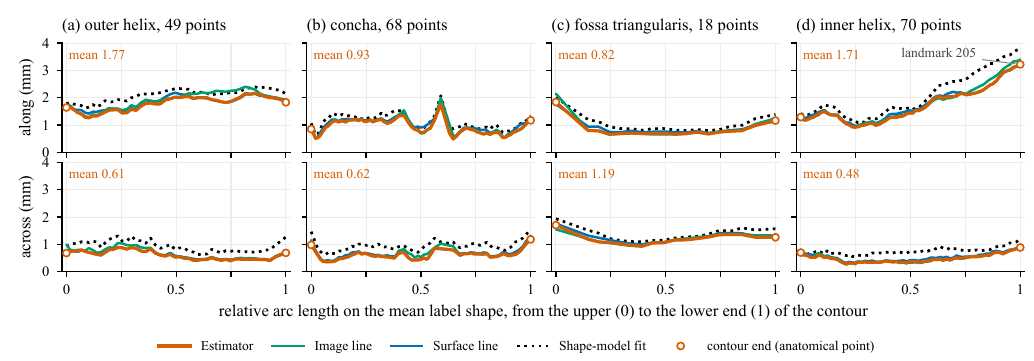}
\caption{Where along each contour the error lies. Mean over the \NEars{} pinnae of the error at every landmark of the
estimator, of the two lines and of the shape-model fit, split into its component along the true contour (top) and
across it
(bottom), against the relative arc length on the mean label shape from the upper to the lower end of the contour.
Circles: the contour ends, the only anatomical points; numbers: the mean of the estimator. Of the squared error,
\MainAlongSqPct\,\% lies along the contours. The fossa triangularis is the one contour on which the across component
(\ErrFusedFossaAcross~mm) exceeds the along one (\ErrFusedFossaAlong~mm), and the largest error sits at the lower end
of the inner helix (landmark \ErrFusedWorstLandmark).}
\label{fig:profiles}
\end{figure*}

The two lines end at \SurfErrMM{} and \ImageErrMM~mm. Their overall means agree to 0.01~mm although their fold
means differ, and their errors are correlated over ears at \CorrImageSurfEar. Against the surface line,
the fusion changes the error by \PFusedSurfDiff~mm \PFusedSurfCI, better on \PFusedSurfSubj{} subjects and in
every fold. Against the image line the change is \PFusedImageDiff~mm \PFusedImageCI, better on
\PFusedImageSubj{} subjects and in every fold. Ensembling is the larger step. Going from the single view
to the ten view groups changes the error by \PImageSingleDiff~mm \PImageSingleCI, on \PImageSingleSubj{}
subjects and in every fold. Going from the best single member to the \NMembers{} members with the prior
changes it by \PSurfBestDiff~mm \PSurfBestCI, on \PSurfBestSubj{} subjects and in every fold. Averaged over
three seeds, the crop-frame families scratch, hm and pre reach \FamScratchMean, \FamHmMean{} and
\FamPreMean~mm, and the canonical-pose families \FamCanpreMean{} to \FamCanonMean~mm
(Fig.~\ref{fig:training}, Appendix~\ref{app:settings}). The networks fit their training ears much more closely
than new ones. At epoch 100, the six families are at \SurfTrainLastLoMM--\SurfTrainLastHiMM~mm on the
augmented training ears and at \SurfHeldLastLoMM--\SurfHeldLastHiMM~mm on the held-out ears, both as mean
landmark distances.

\subsection{Ablations}
\label{sec:ablation}

\begin{figure}[!tp]
\centering
\includegraphics{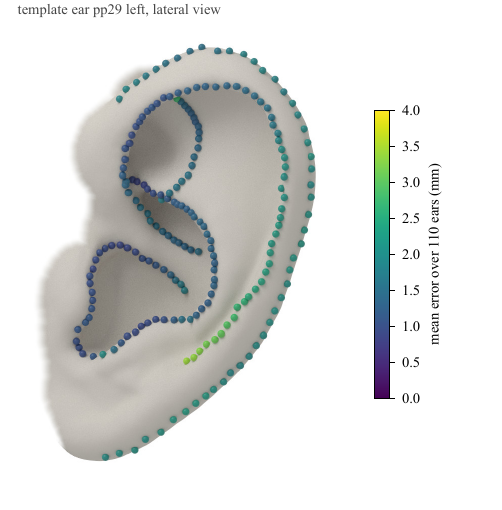}
\caption{Mean error of the estimator at every landmark over the \NEars{} pinnae, out of fold, shown as the colour of
the landmark on the pinna closest to the Procrustes mean of all labels, the pinna of Fig.~\ref{fig:bench}, in the
lateral view. The colour scale is that of Fig.~\ref{fig:qualitative} (0--4~mm, from dark purple for small to yellow for large errors). The error is largest at the lower end of the inner helix, where landmark
\ErrFusedWorstLandmark{} reaches \ErrFusedWorstLandmarkMM~mm.}
\label{fig:errmap}
\end{figure}

None of the three design elements fixed before the networks were trained brings a practical gain on HUTUBS
(Table~\ref{tab:ablation}). The canonical pose makes the surface line worse. Combined with the prior, the nine
canonical-pose members differ from the nine crop-frame members, combined the same way, by
\TTwoCanonDiffThree~mm \TTwoCanonCIThree, and are better on \TTwoCanonSubj{} subjects and in no fold. Without
the prior, the gap is \TTwoCanonNoPriorDiffThree~mm \TTwoCanonNoPriorCIThree. Adding the canonical-pose members
to the crop-frame members also makes the line worse, by \TTwoAllVsCropDiffThree~mm \TTwoAllVsCropCIThree, and
no fold improves. With the prior, the nine crop-frame members reach \CropNineErrMM~mm, so the delivered line of
\NMembers{} members is not its best subset. This observation is post hoc, and the size had been fixed before
the runs. Two features of the data may explain the result. The HUTUBS heads are aligned on the ear
canals, and the rotation into the canonical pose carries the error of the prior, which is
\PriorRepairedErrMM~mm.

\begin{figure}[!tp]
\centering
\includegraphics{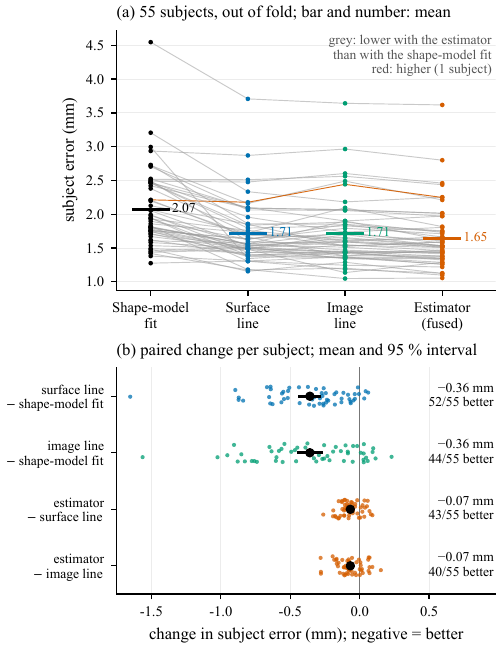}
\caption{The four outputs of the estimator on the \NSubjects{} subjects, out of fold; the error of a subject is
the mean over its two ears. (a)~One line per subject through the shape-model fit, the surface line, the image
line and the estimator; bar and number: the mean; red: the subject whose error is higher with the estimator than
with the shape-model fit. (b)~Change of the error of each subject from one output to the next, with the mean and
its 95\,\% subject-bootstrap interval; right: the mean change and the number of subjects whose error decreases.
The two lines run in parallel, both from the prior.}
\label{fig:stages}
\end{figure}

Contour pooling of the Weiszfeld distances differs from landmark pooling by \TTwoPoolDiffThree~mm
\TTwoPoolCIThree, in its favour on \TTwoPoolSubj{} subjects and in every fold. It meets the adoption rule only
because two nearly identical combinations have a tiny paired variance. At \AblPoolGainRelPct\,\% of the error, the gain
carries no practical weight. The directional fusion differs from its scalar control by
\TTwoDirectionalDiffThree~mm \TTwoDirectionalCIThree. A fixed average of the two lines, with $w = 0.5$ along
and across, differs from the directional fusion by \TTwoHalfDirDiffThree~mm \TTwoHalfDirCIThree. These
comparisons give no evidence that weights chosen per landmark and per direction improve on a constant.

The registered controls give no reason to change the recipe. Synthetic pretraining changes the error of
the single pre members by \TTwoPretrainPreADiffThree{} to \TTwoPretrainPreBDiffThree~mm, in four of five folds
each, and one seed passes the rule. For the canpre members the change is \TTwoPretrainCanpreBDiffThree{} to
\TTwoPretrainCanpreADiffThree~mm. In the full combination, the line with the pretrained members differs from
the same line with the \NControlMembers{} controls in their place by \TTwoPretrainDiffThree~mm
\TTwoPretrainCIThree, with \TTwoPretrainFolds{} folds better, which falls short of the rule. Cutout 0.2 changes
the image line by \TTwoCutoutDiffThree~mm \TTwoCutoutCIThree, with \TTwoCutoutFolds{} folds better, and was
\AblCutoutDecision.

\begin{figure}[!tp]
\centering
\includegraphics{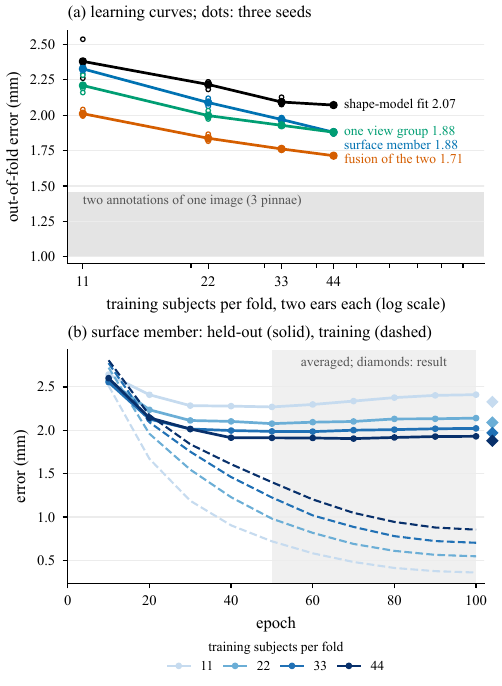}
\caption{Learning curves. (a)~Out-of-fold error against the number of training subjects per fold (logarithmic
scale) for the registered representatives: the shape-model fit, one surface member (scratch), one view group (ResNet-34 U-Net
in the crop frame at $(0^\circ, 20^\circ)$) and their fusion; dots: the three seeds, line: their mean. The
fusion weights and the resampling policy of the fused curve are estimated on all \NTrainSubjects{} training
subjects at every size. Grey band:
the distance between the two annotations of the \NRepeatEars{} repeated pinnae (\RepeatMinMM--\RepeatMaxMM~mm). (b)~Training of the
surface member at each size of the training set: held-out error (solid) and distance on the training ears
(dashed) against the epoch, mean over the seeds; shaded: the averaged epochs; diamonds: the averaged weights.}
\label{fig:curves}
\end{figure}

\begin{figure}[!tp]
\centering
\includegraphics{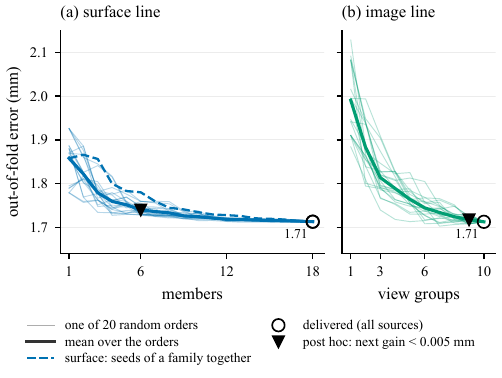}
\caption{Out-of-fold error as sources are added, (a)~surface members and (b)~view groups, with one unit per source
on both axes. Thin: each of \NEnsOrders{} random orders; thick: their mean, for the surface line with one seed of
every family before a second seed of any; dashed: the seeds of a family together. Circle: the delivered ensemble
(\EnsembleSizeSurf{} members, \EnsembleSizeImage{} groups); triangle: post hoc, the size after which one more source
gains less than \PosthocGainMM~mm (\EnsSurfRoundsPosthocKnee{} members, \EnsImagePosthocKnee{} groups). The curves are
descriptive, and no size was chosen from them.}
\label{fig:ensemble}
\end{figure}

\begin{figure*}[!tp]
\centering
\includegraphics{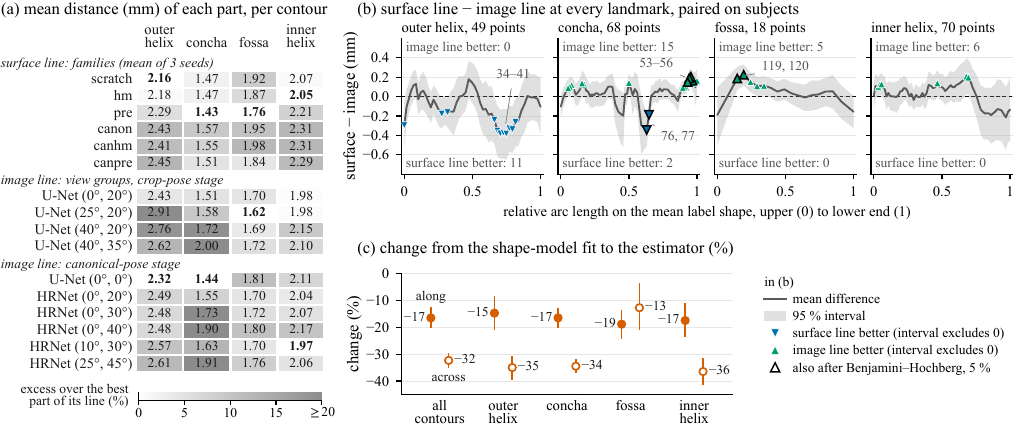}
\caption{Where the parts of the estimator err, out of fold on the \NEars{} pinnae. The analysis is exploratory and
post hoc. (a)~Mean distance per contour of the six families of the surface line (mean over the \NSeeds{} seeds,
members as predicted) and of the \NGroups{} view groups of the image line (raw outputs, not projected onto the
surface; U-Net: ResNet-34 U-Net, HRNet: HRNet-W32, $(\theta, \varphi)$: the view). The shade gives the excess over
the best part of the same line on that contour, and the best is in bold. (b)~Surface line minus image line at
every landmark, paired on subjects, with its 95\,\% subject-bootstrap interval, against the relative arc length on
the mean label shape; triangles: the \EmphSigTotal{} landmarks whose interval excludes 0 without correction (about
\EmphSigChance{} expected by chance), pointing to the better line; black edge: the \EmphSigFDR{} that remain after a
Benjamini--Hochberg correction at 5\,\%. (c)~Change of the components along and across the contour from the
shape-model fit to the estimator, relative to the shape-model fit, with 95\,\% intervals over the same subject
resamples.}
\label{fig:emphasis}
\end{figure*}

\subsection{Error structure, learning curves and ensemble size}
\label{sec:structure}

Most of the error of the estimator lies along the contour (Figs.~\ref{fig:profiles} and~\ref{fig:errmap}). The along component
carries \MainAlongSqPct\,\% of the squared error, with a mean of \MainAlongMM~mm against \MainAcrossMM~mm
across. On the two helix contours the share is \ErrFusedOuterHelixAlongSqPct{} and
\ErrFusedInnerHelixAlongSqPct\,\%. On the fossa triangularis it is \ErrFusedFossaAlongSqPct\,\%, and this is
the one contour on which the across component (\ErrFusedFossaAcross~mm) exceeds the along component
(\ErrFusedFossaAlong~mm). The contour ends err more than the interior points, \ErrFusedAnchorsMM{} against
\ErrFusedInteriorMM~mm. The largest errors sit at the lower end of the inner helix, where landmark
\ErrFusedWorstLandmark{} reaches \ErrFusedWorstLandmarkMM~mm. The shape-model fit and each line share this
structure, with
\ErrStageAAlongSqPct, \ErrSurfaceAlongSqPct{} and \ErrImageAlongSqPct\,\% of the squared error along the
contour. The ASM and the PointNet++-style regression put a smaller share along the contour,
\ErrASMAlongSqPct{} and \ErrPointNetAlongSqPct\,\%, where an error of the same size in every direction would put
one third. Over ears the error runs from \ErrFusedBestEarMM{} to
\ErrFusedWorstEarMM~mm. Fig.~\ref{fig:stages} follows every subject through the four outputs, and
Appendix~\ref{app:more} shows the best, the median and the worst pinna.

With 11, 22, 33 and 44 training subjects per fold (Fig.~\ref{fig:curves}a), the shape-model fit goes from
\LCStageAAtQuarter{} to \LCStageAAtFull~mm. Its last step changes the error by \LCStageALastStep~mm
\LCStageALastStepCI, an interval that neither resolves a change nor establishes a plateau. Neither deep
representative has flattened. The scratch member goes from \LCSurfaceAtQuarter{} to \LCSurfaceAtFull~mm, and
its last step still changes the error by \LCSurfaceLastStep~mm \LCSurfaceLastStepCI. The single view group goes
from \LCImageAtQuarter{} to \LCImageAtFull~mm, with \LCImageLastStep~mm \LCImageLastStepCI{} in the last step.
Their fusion goes from \LCFusedAtQuarter{} to \LCFusedAtFull~mm, with a last step of \LCFusedLastStep~mm
\LCFusedLastStepCI. Its fusion weights and resampling policy are estimated on all \NTrainSubjects{} training
subjects at every size, so the fused curve is not that of a whole pipeline trained on fewer subjects. The fit $a + b/N$ extrapolates the scratch member to \LCSurfaceInvA~mm
(\LCSurfaceInvACI). The single view group tends to \LCImageInvA~mm (\LCImageInvACI). For the fusion, the asymptote
lies at \LCFusedInvA~mm (\LCFusedInvACI). These extrapolations are for orientation only, and four sizes do not
determine $a + bN^{-c}$.

Members are added in random orders of two kinds (Fig.~\ref{fig:ensemble}): in rounds, one seed of every family
before a second seed of any, and in blocks, the three seeds of a family together. The registered rule for the
ensemble size cannot be used as written. It stops when one more source gains less than the half width of the
95\,\% subject-bootstrap interval of the error at that size. This half width, \EnsSurfRoundsHalfOne~mm with one
member and \EnsSurfRoundsHalfFull~mm with all, is the spread of the mean over subjects, whereas no step gains
more than \EnsSurfRoundsMaxGain~mm in rounds and \EnsSurfBlocksMaxGain~mm in blocks. Taken literally, the rule
returns \EnsSurfRoundsKnee{} member and \EnsImageKnee{} view group. After the runs, we therefore kept the upper
bounds fixed before them,
\EnsembleSizeSurf{} members and \EnsembleSizeImage{} groups, and report the curves as descriptive
(Fig.~\ref{fig:ensemble}). The surface line goes from \EnsSurfRoundsOne~mm with one member to
\EnsSurfRoundsFull~mm with all, and the image line from \EnsImageOne{} to \EnsImageFull~mm. A post-hoc knee,
at a gain below \PosthocGainMM~mm, lies at \EnsSurfRoundsPosthocKnee{} members, \EnsSurfRoundsPosthocToFull~mm
above the full line, and at \EnsImagePosthocKnee{} groups, \EnsImagePosthocToFull~mm above it. A second seed
of the first family raises the error by \EnsSurfBlocksGainOneTwoAbs~mm, whereas a second family lowers it by
\EnsSurfRoundsGainOneTwoAbs~mm. For the image curve, $K$, $\gamma$ and $q$ are fixed per fold at the values
of the full ensemble.

\subsection{Where the networks gain and what each part contributes}
\label{sec:emphasis}

This exploratory analysis was made after the results were known and is not covered by the registered rules.
Relative to the shape-model fit, the estimator lowers the across component by a larger share than
the along component, but by a similar amount in millimetres (Fig.~\ref{fig:emphasis}c). The across component
falls by \EmphAcrossRelPct\,\% (95\,\% interval \EmphAcrossRelCI\,\%), from \TOneStageAAcross{} to
\TOneFusedAcross~mm. The along component falls by \EmphAlongRelPct\,\% (\EmphAlongRelCI\,\%), from
\TOneStageAAlong{} to \TOneFusedAlong~mm. In absolute terms the two falls are close, \EmphAcrossAbsMM~mm across
and \EmphAlongAbsMM~mm along. Across the contour, the fall is \EmphAcrossRelOuterPct, \EmphAcrossRelConchaPct{}
and \EmphAcrossRelInnerPct\,\% on the outer helix, the concha and the inner helix, but only
\EmphAcrossRelFossaPct\,\% (\EmphAcrossRelFossaCI\,\%) on the fossa triangularis.

Within each line, the parts differ by contour (Fig.~\ref{fig:emphasis}a). Among the view groups, the ResNet-34
U-Net in the canonical pose at $(0^\circ, 0^\circ)$ is best on the outer helix and the concha, and the three most
tilted views, with $\varphi \ge 35^\circ$, are the worst on the concha. Among the surface families, pre, which
reads the prior, is best on the concha and the fossa triangularis.

Yet the two lines err alike. Their mean errors correlate at \EmphCorrLandmark{} over the landmarks and at
\CorrImageSurfEar{} over the ears, and their error vectors have a cosine of \EmphCosine. At \EmphSigTotal{} of the
\NLandmarks{} landmarks, the 95\,\% interval of their paired difference excludes 0 (Fig.~\ref{fig:emphasis}b).
These intervals are not corrected for the \NLandmarks{} comparisons, and about \EmphSigChance{} would exclude 0 by
chance alone. The surface line is better at \EmphSigSurf{} of them, mostly landmarks \EmphSurfOuterRange{} on the
outer helix, and the image line at \EmphSigImage, on the concha, the fossa triangularis and the inner helix. After
a Benjamini--Hochberg correction at 5\,\%, \EmphSigFDR{} remain, all on the concha and the fossa triangularis.

The fusion thus gains by averaging the two lines rather than by dividing the work between them. The plain
midpoint of the two lines, without weights or post-processing, differs from the estimator by
\EmphMidpointDiffThree~mm \EmphMidpointCIThree. Two oracles that read the labels, also without post-processing,
do not do clearly better. The one that takes at each landmark the line that is better over all ears changes the
error by \EmphOracleLandmarkDiffThree~mm \EmphOracleLandmarkCIThree, so it is worse than the fusion. The one that
picks the better line for each ear changes it by \EmphOracleEarDiffThree~mm \EmphOracleEarCIThree, a difference
that the data do not resolve.

\subsection{Label repeatability}
\label{sec:repeat}

Three pinnae of the published data carry a second annotation of the same depth image
(Appendix~\ref{app:more}). After the same lifting, the two annotations differ by \RepeatMeanMM~mm on average,
and by \RepeatMinMM{} to \RepeatMaxMM~mm on the single pinnae. The mean component is \RepeatAlongMM~mm along
the contour and \RepeatAcrossMM~mm across it, and the distance in the image is \RepBPx--\RepAPx{} pixels.
These distances show how far two annotations of one image can differ. The source does not say who made them,
and three pinnae of two heads, one of them the simulator, support no statement about the annotation error of
the benchmark. In particular, they do not set a floor for the error of an estimator. On the same pinnae the
estimator is at \EstOnRepeatMM~mm. It reaches \EstAMean{} and \EstBMean~mm out of fold on the two ears of
pp22, and \EstCMean~mm on the right ear of pp01, a head outside the benchmark, with the released model.

\section{Acoustic evaluation}
\label{sec:acoustics}

\begin{figure*}[!tp]
\centering
\includegraphics{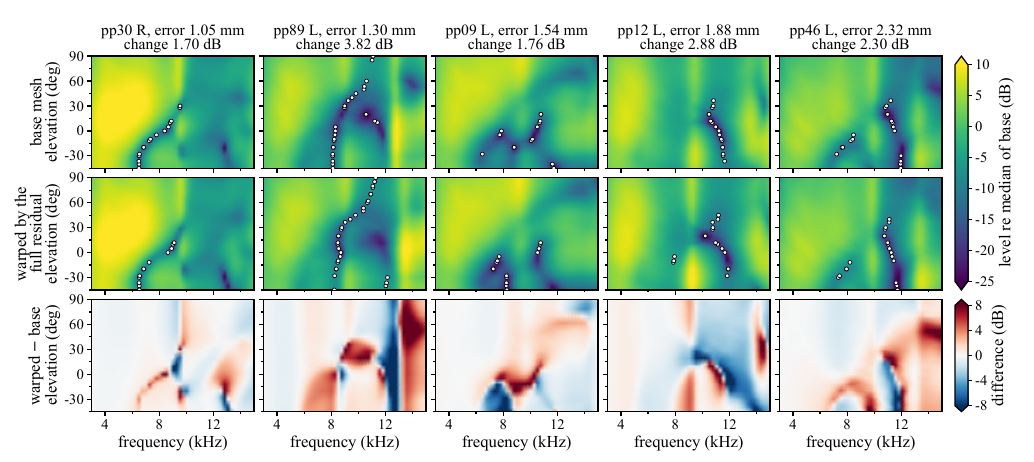}
\caption{What the residual of the estimator does to the HRTF of a pinna. Frontal median-plane HRTFs of five of the
\NStudyEars{} study ears, spread over the error range (the 1st, 3rd, 5th, 8th and 10th by out-of-fold landmark
error); column titles: ear, landmark error and spectral change over all \BEMDirections{} directions. Rows: the base
mesh, the mesh warped by the full residual, and their difference (warped $-$ base), as elevation--frequency maps of
the \BEMDirMedianPlane{} median-plane directions (\BEMFreqLoKHz--\BEMFreqHiKHz~kHz, linear interpolation in
elevation). The two level maps of an ear are relative to the median level of its base map, on one colour scale for
all ears, and the differences share one diverging scale, clipped at $\pm 8$~dB. White dots: N1 in every direction
where it is found. Appendix~\ref{app:acoustic} shows all \NStudyEars{} ears.}
\label{fig:maps}
\end{figure*}

\begin{figure}[!t]
\centering
\includegraphics{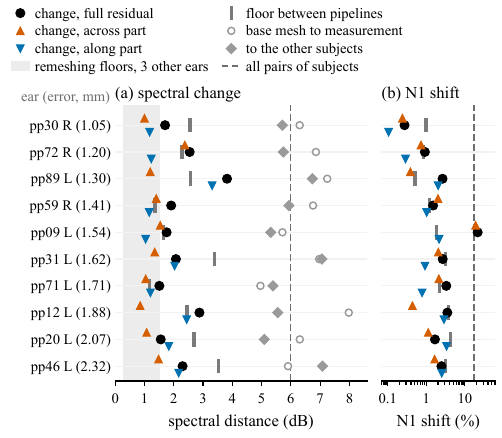}
\caption{Spectral change of every study ear against its references. One row per study ear, ordered by its
out-of-fold landmark error (in brackets, mm). (a)~Spectral distance between the base mesh and the mesh warped by
the full residual, by its across part or by its along part, as the median over the \BEMDirections{} directions.
References of the same ear: the floor between pipelines (base mesh against the HUTUBS simulation of the ear), the
distance of the base mesh to the HUTUBS measurement, and the median distance of the subject to the other subjects
in the HUTUBS simulations. Shaded: the range of the remeshing floors of the \NPerturbEars{} perturbation ears
(\PertFloorLoDB--\PertFloorHiDB~dB); dashed: the median over all pairs of subjects (\RefBetweenSimMedDB~dB).
(b)~Shift of N1 for the same warps and for the floor, with the median over all pairs of subjects
(\RefBetweenNOneMedPct\,\%), on a logarithmic scale. Appendix~\ref{app:acoustic} lists the values.}
\label{fig:studyears}
\end{figure}

This section evaluates the estimator acoustically. It measures how much the residual error of the estimator
changes the simulated HRTF of a pinna and compares this change with the differences between subjects. A second
experiment, with prescribed displacements, helps to interpret the result.

\emph{What is compared.} Every change reported in this section is the difference between two
boundary-element simulations of the same pipeline that differ only in the pinna (Fig.~\ref{fig:maps}). One is the prepared mesh of
a HUTUBS ear (base), the other the same mesh with its pinna moved by a landmark displacement field. None of the three
references is of this kind. The floor compares our base mesh with the HUTUBS simulation of the same ear,
that is, two pipelines. Against the HUTUBS measurement, the distance adds the scanner, the absent torso and the
measurement itself~\cite{brinkmann2019hutubs}. The between-subject distance comes from the HUTUBS
simulations, and our own base solves of other ears give the same order: \OwnBetweenLeftMedDB{} and
\OwnBetweenRightMedDB~dB over \OwnBetweenLeftNPairs{} left and \OwnBetweenRightNPairs{} right pairs, and
\OwnBetweenAllNOneMedPct\,\% for N1. The head-and-neck mesh is remeshed to edges of
\BEMFineEdgeMM~mm within \BEMFineRadiusMM~mm of the ear and of \BEMCoarseEdgeMM~mm elsewhere. The ear canals of
the HUTUBS meshes are closed a few millimetres inside the pinna. The source is one element there, chosen
automatically, not by hand: rays are cast towards the head along the interaural axis from a disc of 3~mm
radius, and the source is the element of the first hit at the tenth percentile of depth from the inside. Where
few rays enter a narrow canal, this element lies on the floor of the concha next to it.
NumCalc~\cite{ziegelwanger2015mesh2hrtf,brinkmann2023mesh2hrtf,kreuzer2024numcalc} solves
\BEMFreqLoKHz--\BEMFreqHiKHz~kHz in steps of \BEMFreqStepHz~Hz. We evaluate the HRTFs on the measured and
simulated HUTUBS directions of the frontal sector, with azimuths within $\pm\BEMSectorAz^\circ$ and
elevations from $\BEMSectorElLo$ to $\BEMSectorElHi^\circ$. The changes use \BEMDirections{} directions,
\BEMDirMedianPlane{} of them in the median plane. The floor uses the \BEMDirSimulated{} simulated directions,
and the comparison with the measurement the \BEMDirMeasured{} measured ones. For each direction, the spectral
distance between two sets of HRTFs is the standard deviation over frequency of their level difference in dB,
which ignores a common offset, and it is summarised by its median over the directions. N1 is the
median-plane minimum of lowest frequency between \NotchBandLoKHz{} and \NotchBandHiKHz~kHz with a prominence
of at least \NotchProminenceDB~dB. Its shift is the median relative change of its frequency over the
directions with a notch in both spectra. We report the number of these directions, because in a single
direction the notch identity can jump between minima. The displacement field is a Gaussian-weighted average
of the landmark displacements (standard deviation \WarpSigmaMM~mm) that fades out
\WarpFadeLoMM--\WarpFadeHiMM~mm from the nearest landmark. Because the field is linear, the across and along
fields add up to the full field. The field smooths the displacements, and we describe how much of them it
reproduces by its fidelity: the median over the landmarks of the projection of the field at a landmark onto the
displacement of that landmark, divided by the squared length of the displacement. Over the study ears the
fidelity of the full field is \StudyFidelityLo--\StudyFidelityHi.

\begin{figure}[!t]
\centering
\includegraphics{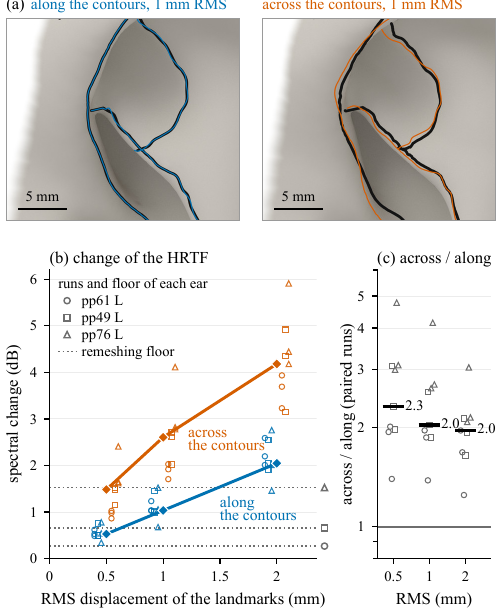}
\caption{Controlled perturbation. (a)~A smooth random field of 1~mm RMS along (left) and across (right) the
contours on \PertEarA, the first of the \NPerturbEars{} perturbation ears (seed 0), as a close-up of the warped surface where the contours meet: labelled contours in
black, contours through the displaced landmarks in colour. The field of the study is drawn on the scan surface of
the ear. Along the contours the displaced contour stays on the labelled one; across them it leaves it, and the rim
moves. (b)~Spectral change against the RMS displacement of the landmarks for fields along and across the contours
(correlation length \PertCorrLengthMM~mm) on \NPerturbEars{} ears with three seeds per size, \NPertRuns{} solves
(symbol: ear); lines: the median of the nine runs of each kind and size; dotted: the remeshing floor of each ear,
marked by its symbol at the right (\PertFloorADB, \PertFloorBDB{} and \PertFloorCDB~dB for \PertEarA, \PertEarB{}
and \PertEarC). (c)~The across change divided by the along change of the same ear, size and seed (27 pairs), with
the median per size (\PertRatioHalfMed, \PertRatioOneMed{} and \PertRatioTwoMed).}
\label{fig:perturbation}
\end{figure}

\emph{Study ears.} Ten single ears were chosen before any of their solves, one per decile of the out-of-fold
error of the estimator: the ear closest to the middle of the decile. A rule registered before any result was
analysed replaced an ear whose full, across or along field turns a face of the mesh over by the next ear
closest to the same quantile. It replaced \StudyReplacedEars{} by \StudyReplacementEars, respectively. The
base run of one earlier candidate, which is not a study ear, was excluded because the solver wrote an empty
output at one frequency. In the last decile, whose middle lies at \StudyTopDecileTargetMM~mm, the
\StudyTopDecileCandidatesN{} candidates nearest to it turned faces over, and the ear taken lies near the lower
end of the decile. The study ears therefore cover errors up to \StudyMaxEarErrMM~mm, the \StudyMaxQuantile{}
quantile of the \NEars{} ears. The \NEarsAboveStudyMax{} ears above it, with errors up to \AllEarsMaxErrMM~mm,
are not represented: \StudyTopDecileCandidatesN{} of them turned faces over, and the \NEarsAboveStudyMaxUntried{}
largest were not tried. Whether a field turns faces over depends on its pattern and on the mesh, so these
failures do not set an error threshold for the warp. Fig.~\ref{fig:studyears} shows, per ear, the change for
the full residual and for its across and along parts, the shift of N1, the floor and the between-subject
distance, and Appendix~\ref{app:acoustic} lists them.

Warped by its full residual, an ear changes by a median of \StudyChangeFullMedDB~dB
(\StudyChangeFullLoDB--\StudyChangeFullHiDB). The across part of the residual alone changes it by
\StudyChangeAcrossMedDB~dB (\StudyChangeAcrossLoDB--\StudyChangeAcrossHiDB). Its along part alone changes it by
\StudyChangeAlongMedDB~dB, with a range of \StudyChangeAlongLoDB--\StudyChangeAlongHiDB~dB. Within an ear, the
across change is \StudyRatioMed{} times the along change, and this ratio runs from \StudyRatioLo{} to
\StudyRatioHi{} over the ears. N1 moves by \StudyNOneFullMedPct\,\% (\StudyNOneFullLoPct--\StudyNOneFullHiPct),
measured over \StudyNOneDirsLo{} to \StudyNOneDirsHi{} directions per ear. The outlier is
\StudyNOneOutlierEar, where N1 jumps between minima near \StudyNOneOutlierJumpLoKHz{} and
\StudyNOneOutlierJumpHiKHz~kHz in \StudyNOneOutlierJumpN{} of its \StudyNOneOutlierDirs{} directions. In this ear,
the across part alone moves N1 by \StudyNOneOutlierAcrossPct\,\%. The floor between pipelines, \StudyFloorMedDB~dB
(\StudyFloorLoDB--\StudyFloorHiDB), is of the same order as the warp change of \StudyChangeFullMedDB~dB. Of
the ten ears, \StudyAboveFloorN{} change more than their floor and \StudyBelowFloorN{} less. The base meshes lie \StudyMeasuredMedDB~dB from the measurements
(\StudyMeasuredLoDB--\StudyMeasuredHiDB). In the simulations, subjects lie \RefBetweenSimMedDB~dB apart as a
median over all pairs (\RefBetweenSimLoDB--\RefBetweenSimHiDB), and \RefBetweenMeasMedDB~dB apart in the
measurements. Between pairs of subjects, N1 shifts by \RefBetweenNOneMedPct\,\% (Fig.~\ref{fig:studyears}b).

\emph{Controlled perturbation.} The second experiment, which helps to interpret this result, moves a pinna by
a given amount, purely along or purely across its contours (Fig.~\ref{fig:perturbation}). Three ears were drawn with a fixed seed, independently of the estimator. Their pinnae
were moved by smooth random fields with a correlation length of \PertCorrLengthMM~mm and a root-mean-square of
0.5, 1 or 2~mm, three seeds each, for \NPertRuns{} solves. Each ear was also remeshed with edges
\RemeshEdgeScalePct\,\% shorter and solved again. This gives the remeshing floor of the same pipeline, which
is known for these three ears but not for the study ears. It is \PertFloorADB~dB for \PertEarA,
\PertFloorBDB~dB for \PertEarB{} and \PertFloorCDB~dB for \PertEarC. At 1~mm, a field along the contours
changes the HRTF by \PertAlongOneMedDB~dB (\PertAlongOneLoDB--\PertAlongOneHiDB). A field across them changes
it by \PertAcrossOneMedDB~dB (\PertAcrossOneLoDB--\PertAcrossOneHiDB). Paired within ear, size and seed, the
across change is \PertRatioHalfMed, \PertRatioOneMed{} and \PertRatioTwoMed{} times the along change at 0.5, 1
and 2~mm, and \PertRatioAllLo{} to \PertRatioAllHi{} times over the 27 pairs. At 1~mm, N1 moves by
\PertAlongOneNOneMedPct\,\% for the along fields and by \PertAcrossOneNOneMedPct\,\% for the across fields,
and by up to \PertAcrossTwoNOneHiPct\,\% in one across run of 2~mm. Both kinds of field reach the surface
alike, with a fidelity of \PertFidelityLo--\PertFidelityHi. The ratio has a
geometric reason. A field along a contour moves a smooth surface mostly along itself and changes its shape
little, whereas a field across the contour moves the rim (Fig.~\ref{fig:perturbation}a). This is a property of
the warp on a smooth surface. It does not carry over to downstream uses of the landmarks, for which an
along-contour error is as real as any other.

\emph{Interpretation.} The controlled perturbation shows how the simulation responds to prescribed fields: at 1~mm, a field across the contours changes the spectrum
about \AcrossAlongRatio{} times as much as one along them (median ratio). The study ears apply the residual of
the estimator itself, whose mean components are \MainAlongMM~mm along the contours and \ResidAcrossMM~mm across them.
Because the residual lies mostly along the contours, its along part changes the HRTF more than its across part
in \StudyAlongAboveAcrossN{} of the \NStudyEars{} study ears, and the across change is \StudyRatioMed{} times
the along change as a median over the ears. As a whole, the residual changes the simulated HRTF of a pinna by
about \StudyChangeFullMedDB~dB and moves N1 by about \StudyNOneFullMedPct\,\%. This change lies above the
smallest remeshing floor in every study ear, and above the largest in \StudyAboveRemeshHiN{} of the ten; the
exception, \StudyBelowRemeshHiEars, lies just below it. These floors were measured on the three perturbation
ears, not on the study ears. The change is of the same order as the floor between pipelines, which
\StudyAboveFloorN{} ears exceed and \StudyBelowFloorN{} do not. It is about a third of the distance between
subjects, and the shift of N1 about one sixth of the shift between subjects. These findings hold for the
residual of this estimator, for this warp and for ears with errors up to \StudyMaxEarErrMM~mm. They do not
measure what the landmarks do in an anthropometric or parametric pipeline, and they do not show that
millimetre errors are unimportant.

\section{Discussion}
\label{sec:discussion}

The benchmark measures agreement with a 2.5D annotation. Its points were placed on lateral depth images and
then lifted to the surface, so a rim seen at grazing incidence is labelled where it appeared in the side view.
The image line, whose lateral renders resemble the annotated images, may reproduce such conventions of the
annotation view. The surface line does not see the lateral images, yet it reaches the same error.

Along the contours, where \MainAlongSqPct\,\% of the squared error of the estimator lies
(Section~\ref{sec:structure}), the repeated annotations of three published pinnae also differ most
(Section~\ref{sec:repeat}). They are too few to tell how much of the along-contour error is annotation
variability. Systems separate on the across component, which is \MainAcrossMM~mm for the estimator against
\TOneStageAAcross, \TOneASMAcross{} and \TOnePointNetAcross~mm for the shape-model fit, the ASM and the
PointNet++-style regression, and both components should be reported. The two lines share their failure
modes, with per-ear errors correlated at \CorrImageSurfEar. This is why fusing them changes the error by only
\PFusedSurfDiff~mm, less than the spread between folds (\MainFoldLo--\MainFoldHi~mm). The learning curves of
the two lines have not flattened at \NTrainSubjects{} training subjects, which suggests that more annotated
ears would lower the error. Post hoc, the nine crop-frame members with the prior (\CropNineErrMM~mm) beat the
delivered \NMembers{} (\TTwoAllVsCropDiffThree~mm, Table~\ref{tab:ablation}).

Two lines with different backbones on different representations, a DiffusionNet on the ear mesh and
convolutional networks on depth renders, reach the same error (\SurfErrMM{} and \ImageErrMM~mm) and err alike
(Section~\ref{sec:emphasis}). What they have in common is a dense formulation: the image line and the best
surface families read every landmark from a field with one value per pixel or per vertex. These surface
families, scratch and hm, do not read the prior, and they reach \FamScratchMean{} and \FamHmMean~mm against
\FamPreMean~mm for pre. The PointNet++-style baseline instead regresses all landmarks from one global feature
and reaches \PointNetErrMM~mm. We did not evaluate a transformer, so these experiments say nothing about its
accuracy or data needs on this task.

The landmarks are meant as input to the anthropometry of Fantini et al.~\cite{fantini2024smc} and to
parametric pinna models~\cite{perfler2025bezierppm,pausch2026mesh2ppm}. We have not measured what a residual
of \MainErrMM~mm does to those uses. The acoustic evaluation answers for the simulated HRTF only, and an
along-contour error, which the surface absorbs, counts in full for a model that reads positions.

Several limitations remain. The benchmark has \NSubjects{} subjects with one annotation per ear, and only
three pinnae with a second annotation. Of the baselines, the ASM is a reimplementation whose chosen settings
sit at the edge of its grid, and the PointNet++-style network is a direct regression rather than the detector
whose backbone it uses. The evaluation is not fully nested (Section~\ref{sec:post}), and the effect of this on
the reported errors has not been measured. The acoustic evaluation covers ears with errors up to
\StudyMaxEarErrMM~mm, and the \NEarsAboveStudyMax{} ears with larger errors are not represented. Finally, the
released model, which adds a model trained on all ears to every member, is not the evaluated one
(Appendix~\ref{app:settings}).

\section{Conclusion}
\label{sec:conclusion}

We described an estimator for dense pinna landmarks on 3D head meshes. On a public benchmark built from the
HUTUBS head meshes, it reaches \MainErrMM~mm out of fold, against \StageAErrMM~mm for a shape-model fit. Three elements of its design
brought at most \AblPoolGainAbsMM~mm. Most of the residual runs along the contours, the direction in which the
repeated annotations of the published data also differ most. In the acoustic evaluation, on real scans
selected across the error range, without the largest errors, the residual changes the simulated HRTF by about \StudyChangeFullMedDB~dB and moves the
first notch by about \StudyNOneFullMedPct\,\%, against \RefBetweenSimMedDB~dB and \RefBetweenNOneMedPct\,\%
between subjects. The code (MIT licence) is available at
\url{https://github.com/ZhenxianLi/Mesh2PinnaLandmark}, and the lifted labels, folds, out-of-fold predictions,
trained models and simulation results (CC BY 4.0) at \url{https://doi.org/10.5281/zenodo.24894321}.

\section*{Acknowledgment}
Code development and writing were carried out with assistance from generative AI; the authors designed the
study, verified all results and take full responsibility for the content.


\appendices
\renewcommand{\floatpagefraction}{0.65}
\renewcommand{\dblfloatpagefraction}{0.65}

\section{Closed-form scaling of the cached operators}
\label{app:scaling}

Let the crop be scaled by $s > 0$ about a point $\vect{c}$, $\vect{x} \mapsto \vect{c} + s(\vect{x} -
\vect{c})$. Then $\vect{L}$ is unchanged, $\vect{M} \to s^2\vect{M}$, $\lambda_j \to \lambda_j / s^2$,
$\boldsymbol{\Psi} \to \boldsymbol{\Psi} / s$ and $\nabla \to \nabla / s$, and the standardised curvature
feature stays as it is except where its clipping is active. The update thus replaces an eigensolve by a
few vector operations. Every angle of every triangle is unchanged, so the cotangent weights and $\vect{L}$ are unchanged.
Every triangle area, and with it every lumped vertex area, is multiplied by $s^2$: $\vect{M}' = s^2\vect{M}$.
An eigenpair of the original mesh satisfies $\vect{L}\boldsymbol{\psi} = \lambda\vect{M}\boldsymbol{\psi}$, hence
$\vect{L}\boldsymbol{\psi} = (\lambda/s^2)\,\vect{M}'\boldsymbol{\psi}$. The eigenvectors of the scaled mesh
are therefore those of the original, with eigenvalues $\lambda' = \lambda/s^2$, and mass-orthonormality,
$\boldsymbol{\psi}'^\top\vect{M}'\boldsymbol{\psi}' = 1$, gives $\boldsymbol{\psi}' = \boldsymbol{\psi}/s$. On the scaled mesh, the
diffusion of~\eqref{eq:diffusion} is then
\begin{equation}
\boldsymbol{\Psi}' e^{-t\boldsymbol{\Lambda}'} \boldsymbol{\Psi}'^\top \vect{M}'
= \boldsymbol{\Psi}\, e^{-(t/s^2)\boldsymbol{\Lambda}}\, \boldsymbol{\Psi}^\top \vect{M} ,
\end{equation}
the diffusion of the original mesh for the time $t/s^2$, as for heat flow on a scaled surface. The tangent
gradient at vertex $i$ is the least-squares solution $\vect{g}$ of $\vect{g}\cdot\vect{e}_{ij} = f_j - f_i$
over the edges $\vect{e}_{ij}$ of its one-ring, expressed in the tangent frame of $i$. Scaling multiplies every
edge by $s$ and leaves the frames unchanged, so $\vect{g}' = \vect{g}/s$ and $\nabla' = \nabla/s$. Normals do
not change. The mean curvature becomes $H/s$. The curvature feature is $H$ clipped at $\pm 1~\mathrm{mm}^{-1}$,
smoothed over the one-ring and standardised over the mesh, so it is unchanged except at the few vertices where
the clipping is active. On the \ScaleOpsEars{} crops of the check, the feature changes by less than
\ScaleCurvPNinetyNine{} standardised units at 99\,\% of the vertices and by more than 0.1 at
\ScaleCurvShareAboveTenthPct\,\% of them, with a maximum of \ScaleCurvMaxAbs. In a real crop, \ScaleCurvShareClippedPct\,\% of
the vertices are clipped. Positions, the prior and the labels are scaled with the mesh, and the
prior bumps are computed from the scaled positions. The closed form is checked against operators recomputed on
crops scaled by 0.92 and 1.08 with $k = \ScaleOpsKEig$ eigenpairs. The largest relative difference over the
operators is \ScaleOpsMaxRelDiff, on the first eigenvectors, where a near-degenerate pair makes the comparison
sensitive. A diffused signal differs by \ScaleOpsDiffusionRelDiff.

\section{Settings of the estimator}
\label{app:settings}

Here and in the main text, the width of a Gaussian is its standard deviation.

\emph{Shape-model fit, registration.} Every template vertex $\vect{v}_i$ carries an affine transform
$\vect{X}_i \in \mathbb{R}^{4\times 3}$, and optimal-step non-rigid ICP~\cite{amberg2007nicp} minimises
\begin{multline}
E(\vect{X}) = \sum_i w_i \big\lVert [\vect{v}_i^\top\ 1]\,\vect{X}_i - \vect{u}_i^\top \big\rVert^2
 + \alpha^2 \sum_{(i,j)\in\mathcal{E}} \lVert \vect{X}_i - \vect{X}_j \rVert_F^2 \\
 + \beta^2 \sum_l \lVert \vect{q}_l(\vect{X}) - \vect{p}_l \rVert^2 ,
\label{eq:nicp}
\end{multline}
with one sparse linear solve per iteration. Here $\vect{u}_i$ is the closest target point, $w_i \in \{0, 1\}$
drops correspondences beyond 12~mm or at a normal cosine below 0.5, and $\mathcal{E}$ is the set of template
edges. Template landmark $l$ is $\vect{q}_l(\vect{X})$, a fixed barycentric mix of three vertices plus an
offset in the frame of their face, $\vect{p}_l$ is its label, and $\beta = 5$. The stiffness takes the values
200, 50, 20, 10, 5, 2, 1 and 0.5, with three iterations each, and a level ends early when the mean vertex
movement falls below $10^{-3}$~mm. Registration starts from a rigid ICP. The template is reduced by quadric
decimation to 4000 faces and keeps its largest connected component.

\emph{Shape-model fit, model and fitting.} The registered vertex sets are aligned by rigid generalised Procrustes analysis
with three iterations, and the model keeps 60 components. The fit starts at the pose of the mean training ear with
eight iterations of rigid ICP, then runs stages of 10, 20, 40 and 60 components with 12 iterations each. Each
vertex has 12 candidates, the curvature weight is 8, and correspondences beyond 8~mm or at a normal cosine
below 0.3 are dropped. The prior term $\sum_k b_k^2/\sigma_k^2$ has weight 1, the coefficients are clipped at
$3\sigma_k$, and the rigid pose has no scale. The curvature feature is the mean curvature from the cotangent
Laplacian, clipped at $\pm 1~\mathrm{mm}^{-1}$, smoothed by two passes over the one-ring with weight 0.5 and
standardised per mesh. For the corrector, a ridge regression with an unpenalised intercept and a penalty of
3000 maps the 60 coefficients to the 615 landmark coordinates in the model frame.

\emph{Surface line, network and heads.} The 128 eigenpairs are computed by shift-invert with a fixed start
vector and a sign convention (largest entry positive), so that the cached files of a mesh are reproducible.
Tangent gradients come from one-ring least squares. The network has an input layer and four blocks of
width 128, with Gaussian error linear unit (GELU) activations and no dropout, and its initial diffusion times run from $e^{-3}$ to $e^{1}$
over the channels. The scratch head bounds its logits $z_{vl}$ to $\pm 12$ by a scaled $\tanh$ and places
landmark $l$ at
\begin{equation}
\hat{\vect{y}}_l = \sum_v \frac{m_v\, e^{z_{vl}}}{\sum_{v'} m_{v'}\, e^{z_{v'l}}}\, \vect{x}_v ,
\label{eq:softargmax}
\end{equation}
with $m_v$ the vertex areas. The heatmap loss of the hm families is the binary cross-entropy of the logits
against a Gaussian of 2~mm at the label, weighted by vertex area, and enters with weight 0.5. The pre head
receives one Gaussian bump of 1.5~mm per prior landmark as input channels and pools the features with a
Gaussian window of 2~mm, weighted by vertex area. An MLP of width 128 then gives the offset from the prior,
bounded to 6~mm per coordinate by a scaled $\tanh$. The loss is the Huber loss of the landmark distance with a
threshold of 3~mm.

\begin{figure}[!tp]
\centering
\includegraphics{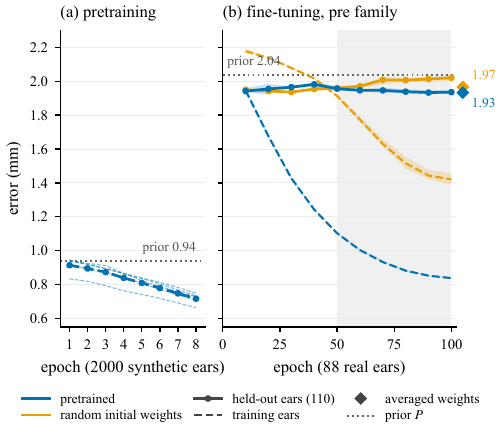}
\caption{Synthetic pretraining and fine-tuning of the pre family. (a)~Mean landmark distance on the synthetic
training ears in each of the eight pretraining epochs, with 2000 synthetic ears per fold pool (thin: the pools;
thick: their mean); dotted: the prior~$P$ on the synthetic ears. (b)~Fine-tuning on the real ears from the
pretrained weights (blue) and from random weights (orange): distance on the training ears (dashed) and
out-of-fold error on the \NEars{} held-out ears (solid), mean over the \NSeeds{} seeds with their range as a band;
diamonds: the averaged weights; dotted: the prior~$P$ on the held-out ears. Pretraining lowers the training
distance at the start and the held-out error of the pre family a little; in the full combination its effect
falls short of the adoption rule (Section~\ref{sec:ablation}).}
\label{fig:pretraining}
\end{figure}

\emph{Surface line, training.} Members are trained with AdamW at a learning rate of $10^{-3}$ and a weight
decay of $10^{-4}$, with the gradient norm clipped at 2. Training runs for 100 epochs of \NTrainEars{} steps,
one ear per step, with a linear warm-up over two epochs and a cosine decay to 2\,\% of the peak. The ears are
rotated about a random axis by up to $5^\circ$ and scaled by up to 8\,\%. Snapshots taken every 10 epochs from
epoch 50 are averaged. The pre and canpre members are pretrained for 8 epochs (Fig.~\ref{fig:pretraining}). This pretraining, shared by the
seeds, uses one pool of 2000 synthetic ears per fold and one for the model trained on all ears. A synthetic
ear has shape coefficients drawn from the dense model of the fold within three standard deviations, the
out-of-model residual of a training registration (clipped at 3~mm per coordinate), the pose of a training ear,
normal noise of 0.05~mm and the triangulation of the template. Its landmarks follow exactly from the template,
and its prior is the prediction of the fold's shape-model fit for it. On real ears, the prior read by the pre and
canpre members is perturbed by a rotation about a random axis by up to $4^\circ$, a translation with a standard
deviation of 0.4~mm per axis, and noise of 0.3~mm per landmark. Members were trained with the cached operators
on the GPU or in host memory, as the memory of the card allowed. The arithmetic is the same, and the reload
check of every member found no difference beyond single-precision rounding.

\emph{Surface line, members.} Out-of-fold error of the families over three seeds, mean (range): scratch
\FamScratchMean{} (\FamScratchLo--\FamScratchHi), hm \FamHmMean{} (\FamHmLo--\FamHmHi), pre \FamPreMean{}
(\FamPreLo--\FamPreHi), canon \FamCanonMean{} (\FamCanonLo--\FamCanonHi), canhm \FamCanhmMean{}
(\FamCanhmLo--\FamCanhmHi), canpre \FamCanpreMean~mm (\FamCanpreLo--\FamCanpreHi). Averaging the snapshot
weights from epoch 50 on, against the weights of the last epoch, changes the error by \FamScratchSnapGain{}
(scratch), \FamHmSnapGain{} (hm), \FamCanonSnapGain{} (canon), \FamCanhmSnapGain{} (canhm), \FamPreSnapGain{}
(pre) and \FamCanpreSnapGain~mm (canpre). For the families trained from scratch this is the third largest gain
of the surface line, after the fusion and the ensembling, and the pretrained families gain much less.

\emph{Image line, renders and networks.} The renders have pixels of 0.5~mm and 12 surface samples per pixel
area. Each pixel keeps its outermost sample, empty pixels are filled from the nearest covered one, and the
frame is the crop box seen from the view. The input channels are the depth minus its median over covered
pixels, divided by 15~mm and clipped at $\pm 4$, and the three normal components. In the ResNet-34 U-Net, the
first convolution takes the ImageNet kernel averaged over the colours and shares it among the four input
channels with the same total gain, and a decoder of five upsampling blocks returns to full resolution. The
HRNet-W32 uses its quarter-resolution branch, upsampled and decoded with the input. Output layers start at
zero. A run whose image-plane error on eight training images still exceeds 10~mm at step 500 or 1000 restarts
from another seed, at most twice. With $h = 0.5$~mm the pixel size, the loss of a landmark sums the squared
heatmap error against a Gaussian of 3~mm, times $0.1h^2$, the L1 error of the soft-argmax position over its two
coordinates, times $0.1h$, and the L1 error of the depth offset in units of 15~mm, read at the label and at four
random points shifted by up to one pixel in each image coordinate.

\begin{figure*}[!tp]
\centering
\includegraphics{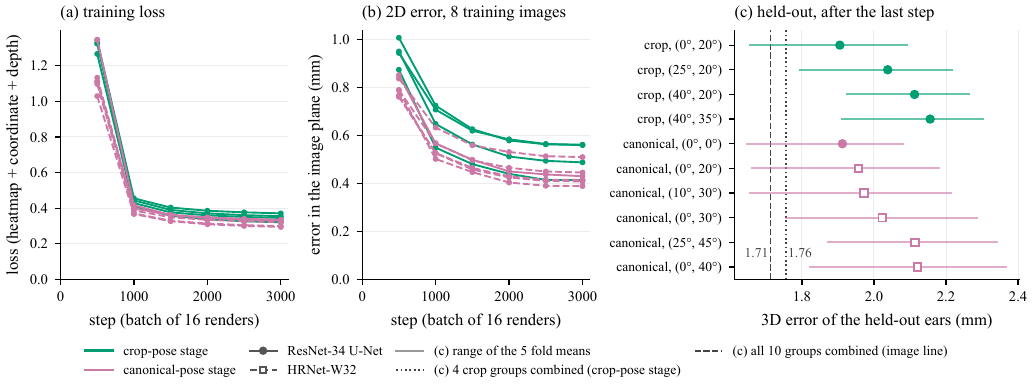}
\caption{Training of the \NGroups{} view groups of the image line, 3000 steps of 16 renders per fold model, mean
over the \NFolds{} fold models. (a)~Training loss (heatmap, coordinate and depth terms), averaged over the 500 steps
before each check. (b)~Error of the decoded 2D positions on eight fixed training images, in the image plane.
(c)~3D error of the held-out ears after lifting, before the combination, measured once after the last step: mean
over the \NEars{} ears (marker) and range of the \NFolds{} fold means (bar); dotted and dashed: the four crop-frame
groups combined (\ImageFirstStageErrMM~mm) and all \NGroups{} groups combined (\ImageErrMM~mm). Panels (b) and (c)
show different quantities, 2D on training images and 3D on held-out ears, so they cannot be compared to estimate a
gap between training and test; the held-out error was not recorded during training.}
\label{fig:imagetraining}
\end{figure*}

\emph{Image line, training and decoding.} The networks are trained with AdamW, a weight decay of $10^{-4}$, a
one-cycle schedule with 10\,\% warm-up and the gradient norm clipped at 5. A fold model trains for 3000 steps
of batch 16 and the model trained on all ears for $3000 \times 110/88$ steps, with a peak learning rate of
$5\cdot 10^{-4}$ for the ResNet-34 and $10^{-3}$ for the HRNet-W32 (Fig.~\ref{fig:imagetraining}). Augmentation draws rotations within
$\pm 10^\circ$, scalings within $\pm 8\,\%$ (the depth relief scaled with them), translations within
$\pm 4$~mm, depth offsets within $\pm 2$~mm and depth noise of 0.3~mm. Cutout is 0, and 0.2 is the registered
alternative. The test-time transforms are the identity and seven small rotations, scalings and shifts (up to
$8^\circ$, 4\,\% and 2~mm). Decoding takes the centroid of the $7\times 7$ window around the peak, or uses DARK
with the width of the training targets (Table~\ref{tab:groups}). Landmark $l$ is lifted from its decoded
position $\vect{u}_l$ by
\begin{equation}
\vect{p}_l = T^{-1}\Big( \vect{c}_v + \vect{R}_v^\top \big( [\,x(\vect{u}_l),\; D(\vect{u}_l) + \delta_l,\;
z(\vect{u}_l)\,]^\top - \vect{c}_v \big) \Big) ,
\label{eq:lift}
\end{equation}
where $x$ and $z$ are the coordinates of $\vect{u}_l$ in the view, $D$ is the rendered depth, $\delta_l$ the
predicted offset at $\vect{u}_l$, $\vect{R}_v$ the rotation of the view about the box centre $\vect{c}_v$, and
$T$ the pose in which the ear was rendered (the identity in the crop frame).

\begin{table}[t]
\centering
\caption{View groups of the image line. $\theta$ turns the ear about the
vertical axis, then $\varphi$ about the front--back axis.}
\label{tab:groups}
\footnotesize
\begin{tabular}{llcl}
\toprule
Pose & Network & $(\theta, \varphi)$ & Decoding \\
\midrule
crop      & ResNet-34 U-Net & $(0^\circ, 20^\circ)$  & centroid \\
crop      & ResNet-34 U-Net & $(25^\circ, 20^\circ)$ & DARK \\
crop      & ResNet-34 U-Net & $(40^\circ, 20^\circ)$ & DARK \\
crop      & ResNet-34 U-Net & $(40^\circ, 35^\circ)$ & DARK \\
canonical & ResNet-34 U-Net & $(0^\circ, 0^\circ)$   & DARK \\
canonical & HRNet-W32       & $(0^\circ, 20^\circ)$  & centroid \\
canonical & HRNet-W32       & $(0^\circ, 30^\circ)$  & centroid \\
canonical & HRNet-W32       & $(0^\circ, 40^\circ)$  & centroid \\
canonical & HRNet-W32       & $(10^\circ, 30^\circ)$ & centroid \\
canonical & HRNet-W32       & $(25^\circ, 45^\circ)$ & centroid \\
\bottomrule
\end{tabular}
\end{table}

\begin{table}[t]
\centering
\caption{Where every estimated quantity comes from, for held-out fold $k$. ``Training labels'': the labels of
the training ears of fold $k$. ``Out-of-fold'': predictions for the training ears of fold $k$, each made by the
model of its own fold. The last two rows are decisions on the recipe, taken once on the five-fold out-of-fold
predictions by rules registered before the runs. The rule of the size curve was found unusable, and the
a-priori upper bound was delivered (Section~\ref{sec:structure}).}
\label{tab:honesty}
\footnotesize
\begin{tabular}{>{\raggedright\arraybackslash}p{0.52\columnwidth}>{\raggedright\arraybackslash}p{0.38\columnwidth}}
\toprule
Quantity & Estimated from \\
\midrule
Template, registrations, dense shape model, curvature prior, corrector & training labels \\
Reference of the canonical pose, surface line & priors $P$ of the training ears \\
Reference of the canonical pose, image line & out-of-fold estimates of the crop-pose stage \\
Shape model of the soft fit, learned resampling positions & training labels \\
Member weights, $p$, pooling & out-of-fold, leave-one-fold-out \\
Group weights, $K$, $\gamma$, $q$ & out-of-fold, leave-one-fold-out \\
Repair threshold $\tau$ & out-of-fold disagreements, no label \\
Fusion weights, resampling policy & out-of-fold \\
Settings of the ASM baseline & inner cross-validation \\
\midrule
Cutout alternative of the image line & adoption rule \\
Delivered ensemble size & upper bound fixed before the runs; the size rule was unusable \\
\bottomrule
\end{tabular}
\end{table}

\emph{Image line, combination.} The shape model of the soft fit is a principal component analysis of the
training labels after generalised Procrustes alignment with scale. A similarity aligns the merged estimate onto
the model mean. With $\vect{r}$ its residual from the model mean, stacked as one vector of coordinates,
$\vect{U}$ the matrix whose rows are the first $K$ components,
$\boldsymbol{\Lambda}$ their variances and $\vect{W}$ the diagonal observation weights, the coefficients are
\begin{equation}
\vect{b} = \big( \vect{U}\vect{W}\vect{U}^\top + \gamma \boldsymbol{\Lambda}^{-1} \big)^{-1}
\vect{U}\vect{W}\vect{r} ,
\label{eq:softfit}
\end{equation}
and the fitted shape is mapped back. Each landmark is weighted by the expected error of the merge there, that
is, the weighted mean of the group errors, raised to the power $-2$ and normalised to a mean of 1. The grid is
$K \in \{0, 20, 40, 60\}$, $\gamma \in \{0.1, 0.3, 1, 3\}$ and $q \in \{4, 8\}$. For the delivered ten-group
line, the leave-one-fold-out selection chose $K = \ImageChosenK$ in every fold
and $q \in \{\ImageChosenQ\}$. For the combination of the four groups of the crop-pose stage, it
chose $K = 60$ in \ImageFirstKSixtyFolds{} folds and $K = 0$ in the other \ImageFirstKZeroFolds.

\emph{Repair, fusion and post-processing.} The repair replaces whole ears, at a threshold of the median plus
five unscaled median absolute deviations. For the fusion, the grid step is 0.1, with a shrinkage of 0.25 towards
the best global pair. The post-processing resamples each contour by a natural cubic spline through its points,
at relative chord-length positions, and then projects the points onto the crop, in two rounds.
Table~\ref{tab:honesty} lists where every estimated quantity comes from.

\emph{Computing.} The networks were trained on one rented RTX 4090 GPU (24~GB), with an RTX 5090 (32~GB) for
part of the image-line alternative and of the learning curves. The surface members use the seeds 0, 1 and 2,
and the subject bootstrap uses the seed 0. The boundary-element solves ran on two local computers.

\emph{Released model.} For every member, the surface bundle ships its five fold models and one model trained
on all \NEars{} ears, averaged with equal weights. After the runs, the weight of the all-ears model was lowered
from 3, a prior choice that cannot be validated on these data, to 1. The out-of-fold numbers come from the
fold models and do not depend on this weight. For the image line, only the all-ears model of every group is shipped.
The released estimator is therefore not the evaluated one. Its error on new subjects has not been measured
and may differ from the out-of-fold values in either direction, and its distance to the labels of a training
head is not an accuracy figure. The prediction for pp01 in Table~\ref{tab:repeat} used this bundle.

\section{Baselines}
\label{app:baselines}

All baselines use the folds, the fold guard and the post-processing of the estimator.

\emph{Mean shape and rigid templates.} The mean shape is the mean training label at its place in the crop
frame. For the rigid template, the template of the fold is moved onto the crop by rigid ICP and carries its
labels. The rigid mean surface is the Procrustes mean of the registered training surfaces, placed by rigid ICP,
with the landmarks read through the template, that is, the shape-model fit without shape coefficients.

\emph{Active shape model.} The ASM~\cite{cootes1995asm} works on lateral depth images, rendered
from the mesh by our reproduction of the published renderer in the pixel frame of the published images. Its
shape model is built on the 2D labels after generalised Procrustes alignment with scale. It keeps components up
to a share of the variance and clips the coefficients at three standard deviations. The profile model uses, at every landmark and every level of
a three-level Gaussian pyramid, the derivative of the depth along the normal of the contour, normalised by its
absolute sum, with a ridge-regularised covariance. The search runs from the mean training shape, coarse to fine.
Each landmark moves to the candidate along its normal whose profile has the smallest Mahalanobis distance, and
the shape model then projects the moved points. The points are lifted as the labels are. Profile half-length, search
half-range, kept variance and iterations per level are chosen per fold by cross-validation over the four
training folds, on the grid $\{4, 8, 12\}$ pixels, $\{2, 4, 6\}$ pixels, $\{0.70, 0.80, 0.90, 0.95, 0.98\}$
and $\{5, 15, 30\}$. The grid was widened twice after pilot runs on the training ears of fold~0, because the
chosen values lay on its edge. This happened before any five-fold run. In the five-fold run the chosen values
again lie at an end of the grid in every fold. The profile half-length sits at its upper end in
all of them, the kept variance at its lower end in \ASMEdgeVarLoFolds, the
iterations at their lower end in \ASMEdgeIterLoFolds{} and the search half-range at an end in
\ASMEdgeSearchFolds. The ASM may therefore not have reached its best. It is a reimplementation of the scheme,
not the model of~\cite{fantini2021i3da}.

\emph{PointNet++-style regression.} This baseline uses the backbone of O'Sullivan and
Zafeiriou~\cite{osullivan2020ear} but regresses all landmarks directly, instead of using per-point
classification and offsets. Its input is 4096 points of the crop, chosen by farthest point sampling, with their
normals. Three set-abstraction levels~\cite{qi2017pointnetpp} (1024, 256 and 64 centroids, ball radii of 4, 8
and 16~mm, 32 neighbours) and a global level feed a fully connected head, which regresses the offsets of the
landmarks from the mean training shape. Its last layer is initialised at zero. Training uses an L1 loss and
AdamW at $10^{-3}$ with a cosine schedule, for 300 epochs of batch 16, with rotations within $\pm 5^\circ$,
scalings within $\pm 5\,\%$ and a jitter of 0.1~mm. Eight test-time poses are used. The recipe was fixed a priori, and the weights of the last
epoch are used. At the last epoch, its training loss, a mean absolute error per coordinate on augmented
batches, is \PointNetTrainLossLo--\PointNetTrainLossHi~mm over the folds. Its out-of-fold error,
\PointNetErrMM~mm, is a mean Euclidean distance after test-time averaging and post-processing, so the two do not
measure a gap between training and test. Of its squared error, \ErrPointNetAlongSqPct\,\% lies along the
contour, against \MainAlongSqPct\,\% for the estimator.

\emph{Single-view heatmap network.} This baseline is the crop-pose group at $(0^\circ, 20^\circ)$ on its own,
with the post-processing of the other systems. The plan of the experiments asked for a side-view group without
naming one, and this group was entered in the registry only after the runs. It was not chosen by its error: it
is the group that represents the image line in the learning curves, fixed before any training. The plain side
view, $(0^\circ, 0^\circ)$, belongs to the canonical-pose stage, which depends on the merged crop-pose stage, so
it is not a single-view system.

\section{Additional tables and figures}
\label{app:more}

\begin{figure*}[!tp]
\centering
\includegraphics{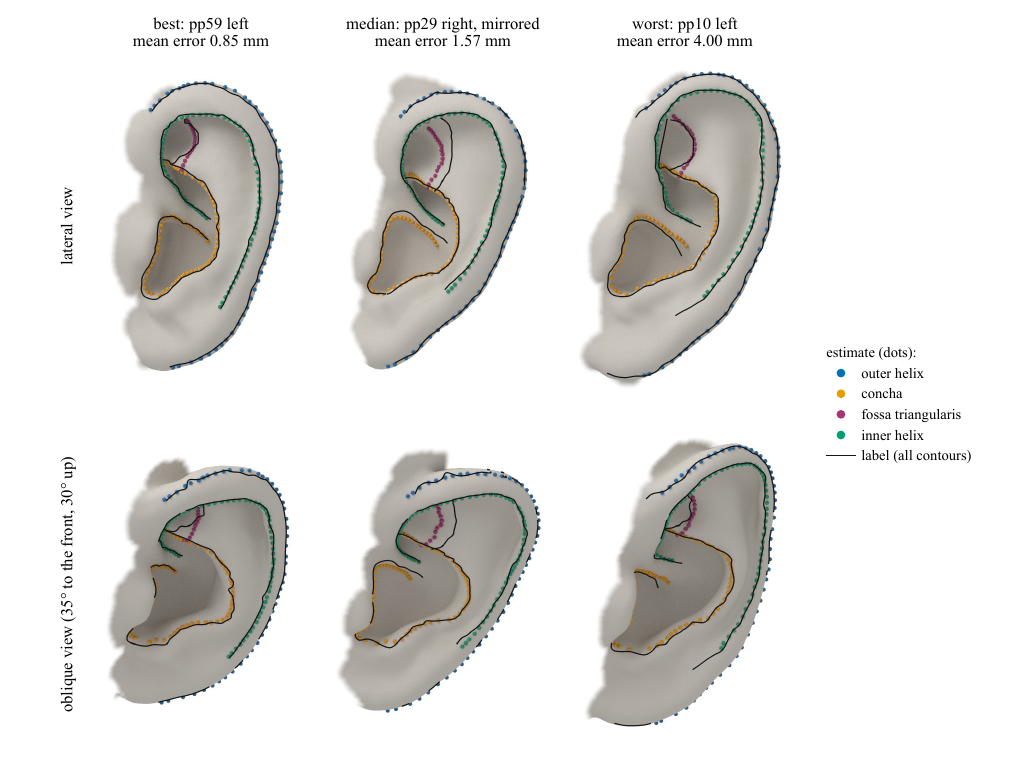}
\caption{The best, the median and the worst pinna by the out-of-fold error of the estimator (titles: ear and
error), in the lateral view (top) and in an oblique view, 35$^\circ$ to the front and 30$^\circ$ up (bottom). Dots:
the estimated landmarks on the outer helix (blue), the concha (orange), the fossa triangularis (purple) and the
inner helix (green); black lines: the labels. All panels share one scale, and right ears are mirrored into left
ears. Most of the difference runs along the contours.}
\label{fig:gallery}
\end{figure*}

\begin{figure*}[!tp]
\centering
\includegraphics{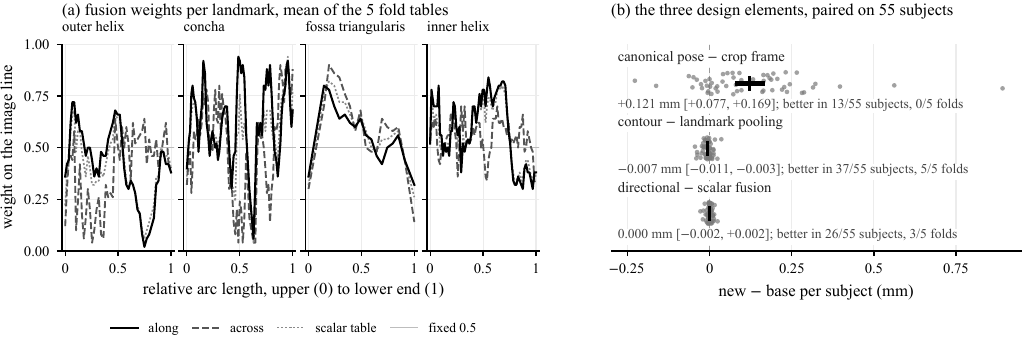}
\caption{The three design elements that brought no practical gain. (a)~Weight of the image line in the fusion at
every landmark, along (solid) and across (dashed) the contour, as the mean of the \NFolds{} fold tables, with the
scalar table (dotted) and the fixed average of 0.5; the weights vary from landmark to landmark around 0.5. (b)~New
minus base per subject, out of fold, for the canonical pose against the crop frame (nine members and the prior
each), contour against landmark pooling, and directional against scalar fusion; bar: 95\,\% subject-bootstrap
interval; tick: mean. Table~\ref{tab:ablation} gives the values.}
\label{fig:null}
\end{figure*}

\begin{figure*}[!tp]
\centering
\includegraphics{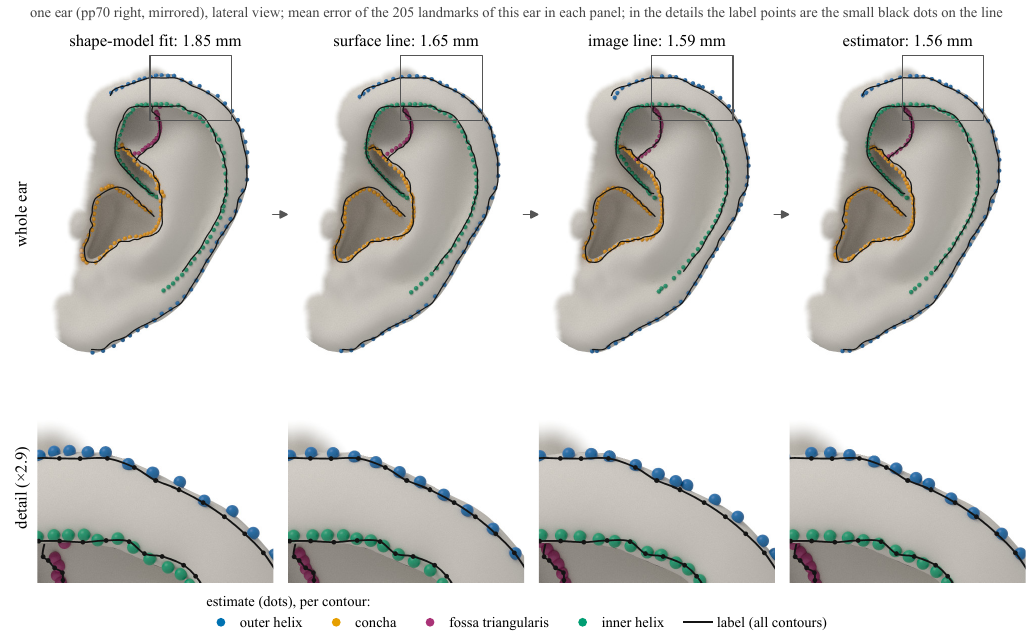}
\caption{One pinna through the four stages, out of fold: the \MethodEarSide{} ear of \MethodEarSubject, mirrored,
the typical pinna of Fig.~\ref{fig:method}. Top: the shape-model fit, the surface line, the image line and the
estimator, with the error of the pinna. Bottom: the same estimates magnified on the part of the ear where the error, averaged over
seven neighbouring landmarks of one contour, drops most from the shape-model fit to the estimator (frame in the top row); the
label points are the small black dots on the label line.}
\label{fig:progression}
\end{figure*}

\begin{figure}[!tp]
\centering
\includegraphics{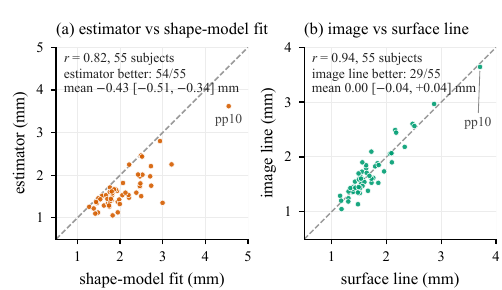}
\caption{Paired comparisons per subject, out of fold; the error of a subject is the mean over its two ears, and the
dashed line is the identity. (a)~The estimator against the shape-model fit: the subject errors correlate at
\CorrFusedStageASubj, and the estimator is better for \TOneFusedDeltaASubj{} of the \NSubjects{} subjects. (b)~The
image line against the surface line: the subject errors correlate at \CorrImageSurfSubj, so the two lines fail on
the same subjects.}
\label{fig:paired}
\end{figure}

Fig.~\ref{fig:gallery} shows the labels and the out-of-fold estimates of the best, the median and the worst pinna
of the estimator, and Fig.~\ref{fig:null} the three design elements of Table~\ref{tab:ablation} that brought no
practical gain. Fig.~\ref{fig:progression} follows one pinna through the four stages of Fig.~\ref{fig:method},
Fig.~\ref{fig:paired} compares systems subject by subject, and Table~\ref{tab:repeat} gives the repeated
annotations of Section~\ref{sec:repeat}.

\begin{table}[!tp]
\centering
\caption{Second annotations of identical depth images in the published data against the first, after the same
lifting to 3D, and the estimator on the same pinnae. The columns give, in mm, the mean 3D distance and its
components along and across the contour of the first annotation, and the mean distance in the image (pixels of
about 0.5~mm). The head pp01 is the FABIAN head and torso simulator, outside the benchmark. Its estimate comes
from the released model, whereas the two pp22 estimates are out of fold.}
\label{tab:repeat}
\footnotesize
\setlength{\tabcolsep}{4pt}
\begin{tabular}{@{}lcccc@{}}
\toprule
 & Mean & Along & Across & Image (px) \\
\midrule
\multicolumn{5}{@{}l}{\emph{Second annotation against the first}} \\
pp22 left (pp88)   & \RepAMean & \RepAAlong & \RepAAcross & \RepAPx \\
pp22 right (pp88)  & \RepBMean & \RepBAlong & \RepBAcross & \RepBPx \\
pp01 right (pp96)  & \RepCMean & \RepCAlong & \RepCAcross & \RepCPx \\
Mean of the three  & \RepeatMeanMM & \RepeatAlongMM & \RepeatAcrossMM & -- \\
\midrule
\multicolumn{5}{@{}l}{\emph{Estimator on the same pinnae}} \\
pp22 left          & \EstAMean & \EstAAlong & \EstAAcross & -- \\
pp22 right         & \EstBMean & \EstBAlong & \EstBAcross & -- \\
pp01 right         & \EstCMean & \EstCAlong & \EstCAcross & -- \\
Mean of the three  & \EstOnRepeatMM & \EstOnRepeatAlongMM & \EstOnRepeatAcrossMM & -- \\
\bottomrule
\end{tabular}
\end{table}

\section{Acoustic evaluation}
\label{app:acoustic}

\begin{figure}[!tp]
\centering
\includegraphics{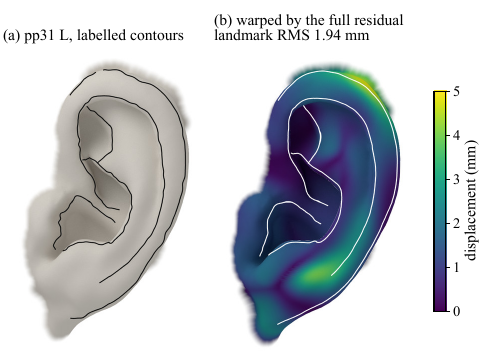}
\caption{The warp of the acoustic evaluation, shown on \StudyEarF, the sixth of the \NStudyEars{} study ears by error
(\StudyEarFErr~mm). (a)~Labelled contours. (b)~The
pinna moved by the displacement field of its full out-of-fold residual (Gaussian-weighted average of the landmark
displacements, standard deviation \WarpSigmaMM~mm, fading out \WarpFadeLoMM--\WarpFadeHiMM~mm from the nearest landmark), coloured by
the length of the displacement, with the contours through the displaced landmarks (white). The field is drawn on
the scan surface of the ear; the solved mesh has edges of \BEMFineEdgeMM~mm near the ear.}
\label{fig:warp}
\end{figure}

\begin{figure*}[!tp]
\centering
\includegraphics{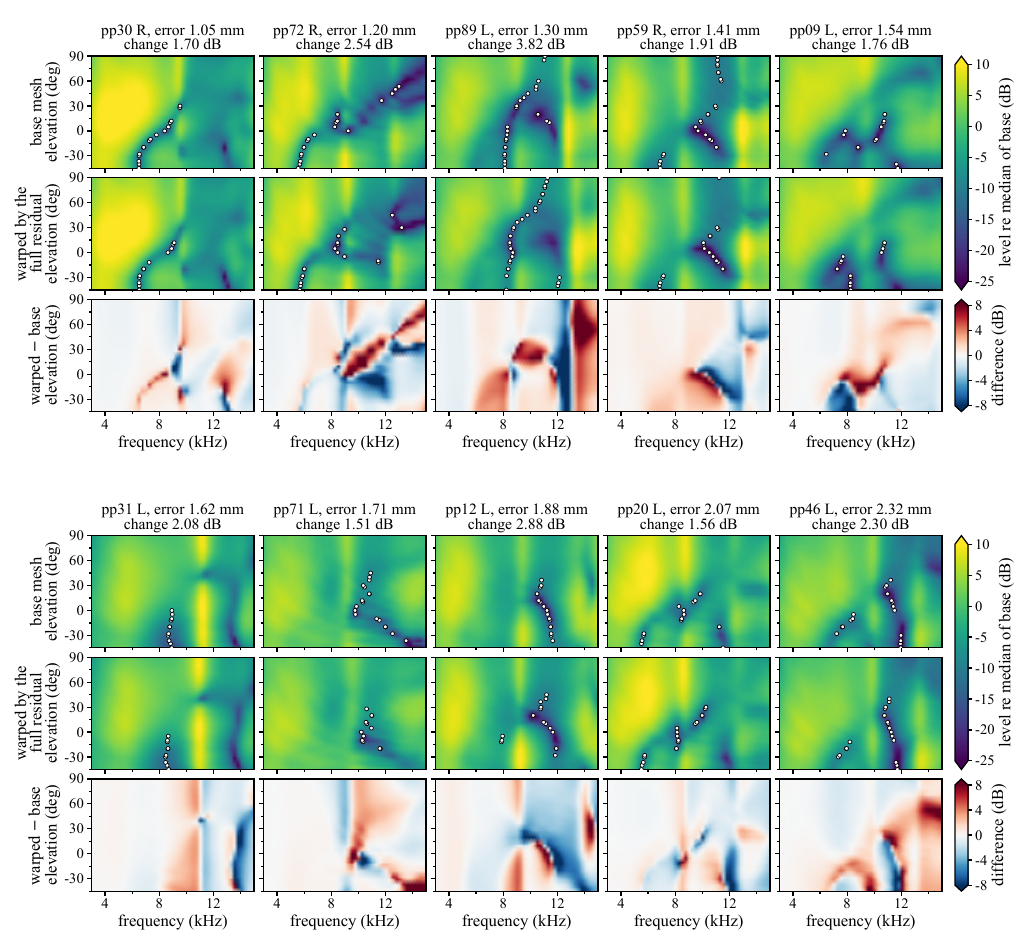}
\caption{Frontal median-plane HRTFs of all \NStudyEars{} study ears, ordered by their out-of-fold landmark error
(column titles: ear, error and spectral change over all \BEMDirections{} directions). Rows of each block: the base
mesh, the mesh warped by the full residual, and their difference (warped $-$ base), as elevation--frequency maps of
the \BEMDirMedianPlane{} median-plane directions ($\BEMSectorElLo$ to $\BEMSectorElHi^\circ$,
\BEMFreqLoKHz--\BEMFreqHiKHz~kHz, linear interpolation in elevation). The two level maps of an ear are relative to
the median level of its base map, on one colour scale for all ears, and the differences share one diverging scale,
clipped at $\pm 8$~dB. White dots: N1 in every direction where it is found, the minimum of lowest frequency between
\NotchBandLoKHz{} and \NotchBandHiKHz~kHz with a prominence of at least \NotchProminenceDB~dB.}
\label{fig:mapsall}
\end{figure*}

Table~\ref{tab:bem} lists, per study ear, the values of Fig.~\ref{fig:studyears}. Fig.~\ref{fig:warp} shows the
warp of one study ear on its pinna, and Fig.~\ref{fig:mapsall} the frontal median-plane HRTFs of all \NStudyEars{}
study ears.

\begin{table}[!tp]
\centering
\caption{Acoustic effect of the residual error on the \NStudyEars{} study ears. Err.\ is the out-of-fold error
of the ear in mm. One ear was chosen per decile of this error, near its middle; in the tenth decile the ear
taken lies near its lower end, since the candidates nearer the middle turned faces over
(Section~\ref{sec:acoustics}). Change is the spectral change of the mesh warped by the full residual, and
by its across and along parts, against the base mesh (dB). N1 is the shift for the full residual (\%) over $n$
directions. Floor compares the base mesh with the HUTUBS simulation of the same ear. Betw.\ compares the HUTUBS
simulation of the subject with those of the other subjects on the same side, as a median per ear (the median
over all pairs is in the text). The last row gives medians over the ears, and the ranges are in the text.}
\label{tab:bem}
\scriptsize
\setlength{\tabcolsep}{2.6pt}
\begin{tabular}{@{}lcccccrcc@{}}
\toprule
 & & \multicolumn{3}{c}{Change (dB)} & \multicolumn{2}{c}{N1} & Floor & Betw. \\
\cmidrule(lr){3-5}\cmidrule(lr){6-7}
Ear & Err. & Full & Across & Along & \% & $n$ & (dB) & (dB) \\
\midrule
\StudyEarAShort & \StudyEarAErr & \StudyEarAFull & \StudyEarAAcrossDB & \StudyEarAAlongDB & \StudyEarANOne & \StudyEarANOneDirs & \StudyEarAFloor & \StudyEarABetween \\
\StudyEarBShort & \StudyEarBErr & \StudyEarBFull & \StudyEarBAcrossDB & \StudyEarBAlongDB & \StudyEarBNOne & \StudyEarBNOneDirs & \StudyEarBFloor & \StudyEarBBetween \\
\StudyEarCShort & \StudyEarCErr & \StudyEarCFull & \StudyEarCAcrossDB & \StudyEarCAlongDB & \StudyEarCNOne & \StudyEarCNOneDirs & \StudyEarCFloor & \StudyEarCBetween \\
\StudyEarDShort & \StudyEarDErr & \StudyEarDFull & \StudyEarDAcrossDB & \StudyEarDAlongDB & \StudyEarDNOne & \StudyEarDNOneDirs & \StudyEarDFloor & \StudyEarDBetween \\
\StudyEarEShort & \StudyEarEErr & \StudyEarEFull & \StudyEarEAcrossDB & \StudyEarEAlongDB & \StudyEarENOne & \StudyEarENOneDirs & \StudyEarEFloor & \StudyEarEBetween \\
\StudyEarFShort & \StudyEarFErr & \StudyEarFFull & \StudyEarFAcrossDB & \StudyEarFAlongDB & \StudyEarFNOne & \StudyEarFNOneDirs & \StudyEarFFloor & \StudyEarFBetween \\
\StudyEarGShort & \StudyEarGErr & \StudyEarGFull & \StudyEarGAcrossDB & \StudyEarGAlongDB & \StudyEarGNOne & \StudyEarGNOneDirs & \StudyEarGFloor & \StudyEarGBetween \\
\StudyEarHShort & \StudyEarHErr & \StudyEarHFull & \StudyEarHAcrossDB & \StudyEarHAlongDB & \StudyEarHNOne & \StudyEarHNOneDirs & \StudyEarHFloor & \StudyEarHBetween \\
\StudyEarIShort & \StudyEarIErr & \StudyEarIFull & \StudyEarIAcrossDB & \StudyEarIAlongDB & \StudyEarINOne & \StudyEarINOneDirs & \StudyEarIFloor & \StudyEarIBetween \\
\StudyEarJShort & \StudyEarJErr & \StudyEarJFull & \StudyEarJAcrossDB & \StudyEarJAlongDB & \StudyEarJNOne & \StudyEarJNOneDirs & \StudyEarJFloor & \StudyEarJBetween \\
\midrule
Median & & \StudyChangeFullMedDB & \StudyChangeAcrossMedDB & \StudyChangeAlongMedDB & \StudyNOneFullMedPct & & \StudyFloorMedDB & \StudyBetweenMedDB \\
\bottomrule
\end{tabular}
\end{table}

\end{document}